\documentclass[11pt,a4paper]{article}

\usepackage{XCharter}
\usepackage{newtxmath}

\usepackage{graphicx}

\usepackage[a4paper,left=22mm,right=22mm,top=30mm,bottom=29mm,footskip=17.65bp,headheight=21pt,headsep=15pt]{geometry}
\usepackage[dvipsnames]{xcolor}

\usepackage[most]{tcolorbox}
\usepackage{fontawesome5}
\usepackage{fancyhdr}
\definecolor{AbstractBlue}{HTML}{1E3A5F}
\definecolor{AbstractBorder}{rgb}{0.64510,0.78235,0.92549}
\definecolor{AbstractBackground}{rgb}{0.94322,0.96518,0.98808}
\date{}
\fancypagestyle{preprintfirst}{%
  \fancyhf{}\renewcommand{\headrulewidth}{0pt}%
  \renewcommand{\footrulewidth}{0.996bp}%
  \renewcommand{\footrule}{\hbox to\headwidth{\color{gray}\leaders\hrule height\footrulewidth\hfill}}%
}
\renewenvironment{abstract}{%
  \begin{tcolorbox}[enhanced,colback=AbstractBackground,colframe=AbstractBorder,
    boxrule=1.196bp,arc=10bp,boxsep=0pt,left=17.95bp,right=17.95bp,
    top=15bp,bottom=15bp,before skip=0pt,after skip=0pt]
  \centering{\color{AbstractBlue}\bfseries\fontsize{13}{16}\selectfont Abstract\par}
  \vspace{8.6bp}
  \normalfont\fontsize{10}{13}\selectfont
  \setlength{\parindent}{0pt}\setlength{\parskip}{0pt}\ignorespaces
  \rightskip=0pt\relax\leftskip=0pt\relax\parfillskip=0pt plus 1fil\relax
}{%
  \par\vspace{8bp}%
  {\itshape\fontsize{9}{11}\selectfont\noindent\textbf{Keywords:} AI in Science, AI Homogenization, Human-AI Interaction, AI Evaluation\par}%
  \vspace{4bp}%
  {\fontsize{8}{10}\selectfont\noindent\faEnvelope\hspace{3bp}\textbf{Contact:}\hspace{3bp}%
  \href{mailto:meysam.alizadeh@tum.de}{meysam.alizadeh@tum.de}\par}%
  \end{tcolorbox}%
}

\usepackage{amsmath,booktabs,longtable,array,adjustbox,float,fvextra,enumitem,caption,titlesec}
\usepackage[round,authoryear]{natbib}
\usepackage{url}
\usepackage[colorlinks=true,linkcolor=blue,citecolor=blue,urlcolor=blue]{hyperref}
\usepackage{placeins}
\DeclareUnicodeCharacter{2264}{\ensuremath{\leq}}
\DeclareUnicodeCharacter{2265}{\ensuremath{\geq}}
\DeclareUnicodeCharacter{2192}{\ensuremath{\rightarrow}}
\definecolor{promptbg}{RGB}{248,248,248}
\definecolor{promptframe}{RGB}{205,205,205}
\setlist{nosep,leftmargin=*}
\titleformat{\section}{\normalfont\bfseries\fontsize{13}{16}\selectfont}{\thesection.}{0.55em}{}
\titleformat{\subsection}{\normalfont\bfseries\fontsize{11}{14}\selectfont}{\thesubsection.}{0.55em}{}
\titleformat{\subsubsection}{\normalfont\bfseries\fontsize{11}{14}\selectfont}{\thesubsubsection.}{0.55em}{}
\titleformat{\paragraph}[runin]{\normalfont\bfseries}{}{0pt}{}
\titlespacing*{\section}{0pt}{18pt plus 3pt minus 2pt}{8pt}
\titlespacing*{\subsection}{0pt}{13pt plus 2pt minus 1pt}{5pt}
\titlespacing*{\subsubsection}{0pt}{10pt}{4pt}
\titlespacing*{\paragraph}{0pt}{5pt}{0.6em}
\DeclareCaptionLabelSeparator{preprintbar}{\space |\space}
\newcommand{\Description}[1]{} 
\newenvironment{acks}{\section*{Acknowledgments}}{}
\def\scititle{Evaluating Human Intervention to Mitigate Methodological Homogenization in AI-Assisted Research}
\title{\scititle}
\author{%
\begin{tabular}{@{}p{\textwidth}@{}}
\centering\bfseries\fontsize{10.5}{13}\selectfont
Meysam~Alizadeh\textsuperscript{\normalfont 1,2\ensuremath{\ast}},
Nils~A.~Herrmann\textsuperscript{\normalfont 1},
Mohsen~Mosleh\textsuperscript{\normalfont 2},
Fabrizio~Gilardi\textsuperscript{\normalfont 3},
Enkelejda~Kasneci\textsuperscript{\normalfont 1}\\[3bp]
{\normalfont\fontsize{8.5}{10.5}\selectfont
\textsuperscript{\normalfont 1}Technical University of Munich, Germany\quad
\textsuperscript{\normalfont 2}Oxford Internet Institute, University of Oxford, United Kingdom\newline
\textsuperscript{\normalfont 3}University of Zurich, Switzerland}
\end{tabular}}
\hypersetup{pdftitle={\scititle},pdfauthor={Meysam Alizadeh, Nils A. Herrmann, Mohsen Mosleh, Fabrizio Gilardi, Enkelejda Kasneci}}
\renewcommand{\headrulewidth}{0.996bp}
\renewcommand{\footrulewidth}{0.6bp}
\renewcommand{\headrule}{\hbox to\headwidth{\color{gray}\leaders\hrule height\headrulewidth\hfill}}
\renewcommand{\footrule}{\hbox to\headwidth{\color{gray}\leaders\hrule height\footrulewidth\hfill}}

\newsavebox{\preprinttablebox}
\newcommand{\inputpreprinttable}[1]{%
  \begingroup
  \let\preprintoriginaltabular\tabular
  \let\preprintoriginalendtabular\endtabular
  \renewcommand{\tabular}{\leavevmode\setbox\preprinttablebox=\hbox\bgroup\preprintoriginaltabular}%
  \renewcommand{\endtabular}{\preprintoriginalendtabular\egroup\adjustbox{max width=\linewidth}{\usebox{\preprinttablebox}}}%
  #1%
  \endgroup
}
\newcommand{\inputpreprintlongtable}[1]{%
  \begingroup
  \renewcommand{\scriptsize}{\fontsize{7.5}{9}\selectfont}%
  #1%
  \endgroup
}

\begin{document} 

\thispagestyle{preprintfirst}
\vspace*{-48.5pt}
\begingroup\setlength{\parskip}{0pt}\makeatletter
\noindent\hfill{\fontsize{8}{10}\selectfont\strut}\par
\vspace{15bp}
\noindent\textcolor{AbstractBlue}{\rule{\textwidth}{1.196bp}}\par
\vspace{17bp}
{\centering\bfseries\fontsize{16}{19}\selectfont\@title\par}
\vspace{14bp}
\noindent\textcolor{AbstractBlue}{\rule{\textwidth}{1.196bp}}\par
\vspace{20.6bp}
{\centering\setlength{\tabcolsep}{0pt}\@author\par}
\vspace{12bp}
\makeatother\endgroup

\begin{abstract}
  Researchers are beginning to delegate methodological decisions, not just coding, to AI agents, raising concerns that repeated use of the same agents could homogenize research. Prior work found an individual--collective reversal: single agent runs were more methodologically diverse than single human teams, but repeated runs were collectively less diverse. We test whether intervening at four methodological checkpoints (sampling, measurement, model specification, and the rule for drawing a conclusion) can reduce this collective gap. Interventions help when the choice is taken out of the agent's discretion. For Claude Code, random and assigned-team choice bring collective diversity into the human range, and individual runs still spread their choices more evenly than human teams, although their advantage in coverage disappears once specification counts or the coding of human analyses are matched; letting the agent choose, with or without deliberation, does not close the gap. For Codex, assigned-team and underexplored choice also reach the human range collectively, but individual runs narrow until their coverage matches that of a single human team. Separating option generation from selection, we find that Claude Code homogenizes mainly by repeatedly selecting the same alternatives, whereas Codex homogenizes mainly through methodological details it fills in after the high-level choice. Finally, when Opus 4.7 and GPT-5.5 run in a shared minimal scaffold, the individual--collective reversal persists, while the collective differences between Claude Code and Codex largely disappear, suggesting that the scaffold, not only the model, shapes methodological diversity.
\end{abstract}
\vspace{38bp}

\suppressfloats[t]
\begin{figure}[!t]
\centering
\includegraphics[width=\textwidth]{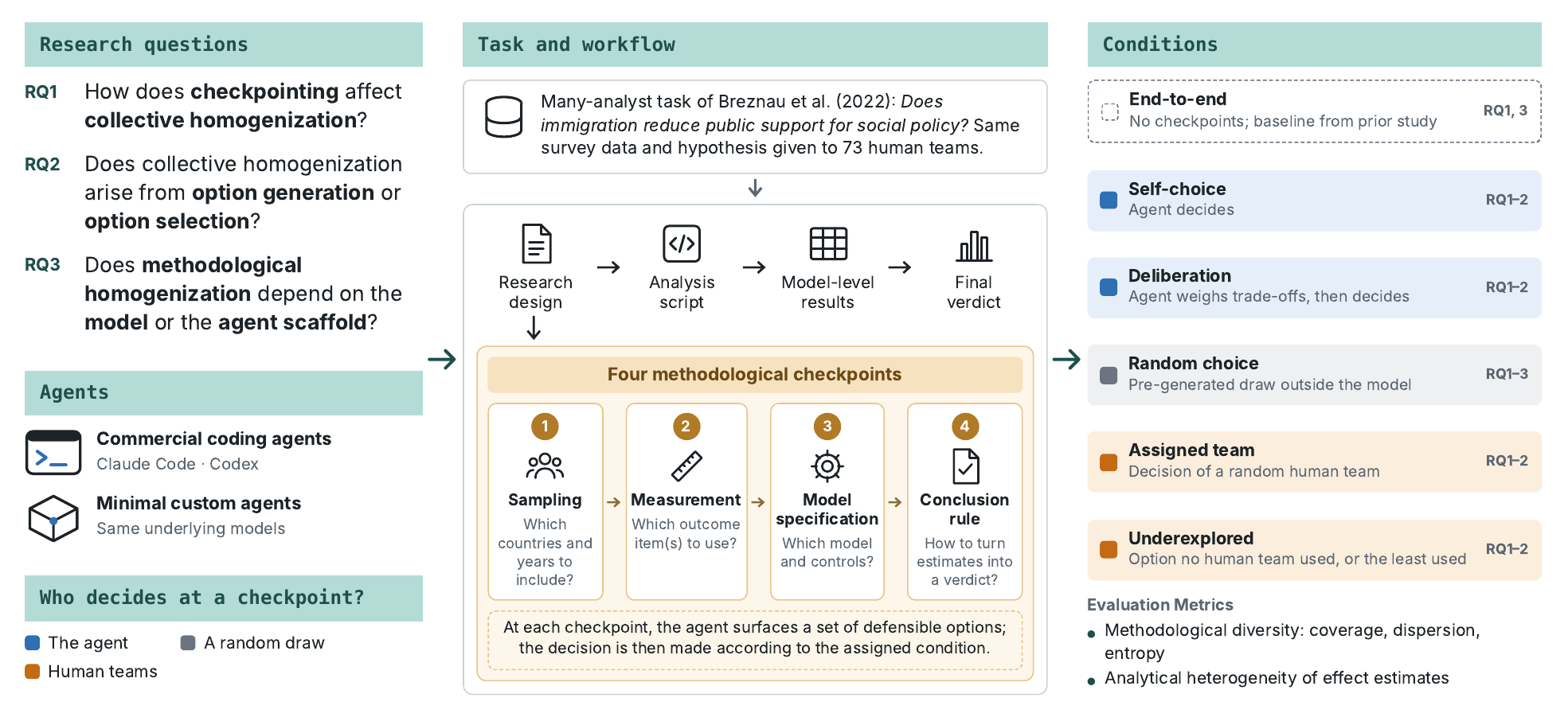}
\caption{\textbf{Experiment design overview.}
Claude Code, Codex, and minimal custom agents built on the same underlying models analyze the many-analyst task of Breznau et al.\ (2022). In the checkpointed conditions, the agent pauses at four methodological decisions and first surfaces a set of alternatives. The next step depends on the assigned condition: the agent selects an option itself, a pre-generated random draw selects one, or a rule based on the human teams’ choices guides it (assigned team, underexplored). The end-to-end condition, in which the agent completes the analysis without pausing, serves as the baseline.}
\Description{A three-panel diagram. The left panel lists four research questions, the two types of agents, and a color key for who decides at a checkpoint. The middle panel shows the analysis pipeline, from research design to analysis script, model-level results, and final verdict, with four methodological checkpoints at the research-design stage. The right panel lists five conditions and the outcomes measured.}
\label{fig}
\end{figure}

\section{Introduction}

In empirical research, researchers are beginning to delegate analytical pipelines to AI coding agents. Coding agents can inspect data, develop methodological approaches, and write and execute code \citep{kwa2026measuring,lu2026towards}. Among social scientists, regular use of coding agents is already common in some disciplines \citep{lyttelton2026coding}, and users appear to grant these systems greater autonomy as they gain experience \citep{mccain2026measuring}. What researchers delegate, therefore, is not simply code generation but also many of the methodological decisions that shape an analysis. This raises a concern about \emph{algorithmic monoculture}: when many researchers rely on the same underlying models, independently produced research may converge on similar topics, ideas, or methodological choices \citep{kleinberg2021algorithmic,bommasani2022picking}. Recent evidence suggests an individual--collective asymmetry: AI assistance can increase diversity in what individual users produce while reducing diversity across users \citep{doshi2024generative,hao2026artificial,alizadeh2026homogenize}.

For methodological choices, this collective deficit matters because empirical research often admits multiple defensible analytical approaches. Researchers testing the same hypothesis on the same data can reasonably disagree about sampling, measurement, specification, and inference \citep{silberzahn2018many,breznau2022observing}. Such disagreement reveals sensitivity to methodological choices. We therefore use human-team diversity as an empirical benchmark for independent methodological variation, not as a normative optimum: diversity is valuable only when it reflects defensible alternatives. If these decisions are delegated to the same AI system, agreement may instead reflect shared analytical preferences. Prior work found that individual runs of Claude Code and Codex explored more methodological choices than individual human teams, while repeated runs followed more similar paths and collectively explored fewer alternatives \citep{alizadeh2026homogenize}. This concentration could arise because agents consider too few alternatives or because they repeatedly favor the same ones; these mechanisms require different interventions.

To distinguish these mechanisms, we introduce a \emph{checkpoint design} that makes methodological alternatives visible and allows us to experimentally vary how they are selected. We examine whether intervention at key methodological decisions can reduce collective homogenization, and under what conditions. Rather than completing an analysis end to end, an agent pauses at four consequential decisions: sampling, measurement, model specification, and the rule used to translate statistical estimates into a substantive conclusion. At each checkpoint, the agent surfaces the defensible alternatives it has identified, after which the decision is made according to an experimentally assigned procedure. This design allows us to examine whether homogenization arises primarily from \emph{option generation}, when agents repeatedly surface a narrow set of alternatives, or \emph{option selection}, when they generate multiple alternatives but consistently choose the same ones.

We compare Claude Code and Codex, and a minimal custom-built agent running the same two models, across six conditions that differ in who makes each methodological choice. In the \emph{end-to-end} baseline, agents complete the analysis without pausing. In the five checkpoint conditions, the agent surfaces its alternatives at each checkpoint, and the choice is then made by the agent itself, with or without first explaining how it weighs the options (\emph{self-choice}, \emph{deliberation}); by an external random draw (\emph{random choice}); or by a rule based on the original human teams' choices, following a randomly assigned team (\emph{assigned-team choice}) or picking the option those teams used least (\emph{underexplored choice}; Section~\ref{sec:conditions}). We measure methodological diversity, as coverage, dispersion, and entropy for single runs and cohorts of runs \citep{alizadeh2026homogenize}, and analytical heterogeneity, the variation in estimated effects. Because checkpoints expose the decision process, we can also observe how many alternatives agents generate and whether they include the choices human teams made.

\subsection{Related Work}

\paragraph{Algorithmic monoculture and methodological diversity.}
Algorithmic monoculture describes the possibility that widespread reliance on the same predictive or decision systems can make otherwise independent decisions increasingly correlated \citep{kleinberg2021algorithmic,bommasani2022picking}. Large language models make correlated errors even across providers \citep{kim2025correlated}, and scholars have warned that widespread AI adoption could create ``monocultures of knowing'' in science \citep{messeri2024artificial}. Empirical work increasingly supports this concern. AI assistance makes individual creative outputs stronger while reducing diversity across outputs \citep{doshi2024generative}, and scientists using AI publish more and receive more citations while collectively concentrating on a narrower range of topics \citep{hao2026artificial}. The same pattern appears in methodological choice: AI coding agents can explore broadly within a single analysis while repeated runs converge on a more limited set of methods \citep{alizadeh2026homogenize}. This matters because methodological multiplicity is not necessarily a defect of empirical research. Homogenization is therefore particularly consequential in science: agreement among analyses is less informative if the analyses repeatedly traverse the same methodological paths.

\paragraph{Option generation, selection, and human intervention.} Collective concentration can arise at different stages of decision-making. Agents may fail to generate important alternatives, or they may generate them but repeatedly select the same ones. Existing evidence supports both possibilities. Language-model analysts recover only a fraction of the justifiable analytical decisions identified by expert researchers \citep{gu2024blade}, suggesting limitations in option generation. At the selection stage, models exhibit systematic preferences including sensitivity to option position \citep{zheng2023large}, attraction toward common responses \citep{li2025chatgpt}, and reduced output diversity after preference fine-tuning \citep{kirk2024understanding}. Research on mixed-initiative systems and adjustable autonomy has long examined how decision authority should be divided between people and machines \citep{horvitz1999principles,scerri2002towards}. Recent work extends these questions to coding and data-analysis agents, emphasizing steerability \citep{wang2026position} and showing that human--AI collaboration can outperform full autonomy in some settings \citep{shao2026collaborative,luo2026agentds}. However, human--AI combinations often fail to outperform their strongest component \citep{vaccaro2024combinations}, and merely placing a human in the loop does not guarantee meaningful oversight \citep{sterz2024quest}. A further possibility is that changing the agent's decision procedure alters selection even without external human choice. Asking an agent to explain how it weighs alternatives may induce additional comparison, although generated explanations do not necessarily reveal the process that produced a model's output \citep{turpin2023language}, and reduced output diversity may be difficult to reverse through inference-time interventions alone \citep{karouzos2026does}. 

\subsection{Contributions}

\begin{itemize}

    \item A checkpoint-based experimental study of methodological decision-making by AI coding agents, comparing end-to-end autonomy with five intervention procedures across four consequential research decisions: sampling, measurement, model specification, and conclusion rule.

    \item Evidence on the mechanisms of \emph{algorithmic monoculture}, separating limitations in \emph{option generation} from systematic \emph{option selection}.

    \item Evidence on whether methodological homogenization depends on the model or the agent scaffold.

\end{itemize}

\section{Research Questions}

We study whether intervening at key methodological checkpoints can reduce the collective homogenization of AI-generated analyses, and whether any change in diversity depends on the alternatives agents generate, how those alternatives are selected, and whose judgment guides the final choice. We investigate three research questions:

\begin{itemize}

    \item \textbf{RQ1: Does checkpointing reduce collective homogenization, and does it depend on who decides?}
    Does pausing agents at consequential methodological decisions increase diversity across independent analyses relative to end-to-end autonomy, and how does this change when the choice is made by the agent itself, with or without deliberation, by random selection, or by rules based on human teams’ choices?

    \item \textbf{RQ2: Does collective homogenization arise from option generation or option selection?} Is it driven by the alternatives agents generate, or by systematic preferences when selecting among those alternatives?

    \item \textbf{RQ3: Does methodological homogenization depend on the model or the agent scaffold?}
    Do commercial coding agents produce more or less concentrated analyses than minimal custom agents built on the same underlying models, and does the scaffold change the alternatives agents generate, the choices they make, or both?

\end{itemize}

\section{Experimental Setup}
\label{sec:exp_setup}

\paragraph{Agents and execution environment.}
We evaluate two frontier coding agents: Claude Code (Claude Opus 4.7, \textit{Extra-High}) and Codex (GPT-5.5, \textit{Extra-High}) in a sandboxed CLI environment. Each agent operates in an isolated workspace with shell and package access. The workspace contains the ISSP \textit{Role of Government} waves I--V, the country--year macro panel from Breznau et al.~\citeyearpar{breznau2022observing}, Brady and Finnigan's~\citeyearpar{brady2014does} country file, and a data dictionary, but no analysis code. As a validation check, both agents exactly reproduce all 72 country-level coefficients from Brady and Finnigan when given the original code and recover the direction and significance of most effects from the methods description alone. End-to-end runs (30 per agent) were collected in September 2026 using Claude Code CLI with Claude Opus 4.7 (extra-high effort) and Codex CLI with GPT-5.5 (extra-high reasoning). All intervention runs were collected in October 2026 with the same CLI; the custom-agent runs used OpenRouter in October 2026.




\subsection{Checkpoint Protocol}
\label{sec:checkpoint_protocol}

Our central intervention inserts four checkpoints into an otherwise autonomous analysis: (1) sample construction, (2) measurement, (3) model specification, and (4) translation of statistical results into a substantive conclusion. At each checkpoint, the coordinator first asks the agent to surface the defensible options it is considering. Only afterward does it provide the condition-specific instruction specifying how the option is selected. This ordering separates option generation from selection at each checkpoint: the selection rule is revealed only after the agent has surfaced its alternatives. Earlier selections can nevertheless affect the options generated at later checkpoints, a form of path dependence that we examine explicitly in RQ2. For each agent and experimental condition, we conduct 15 independent runs. Full checkpoint prompts and coordinator messages are provided in Appendix~\ref{app:checkpoint-prompts}.

\subsection{Experimental Conditions}
\label{sec:conditions}


We compare six conditions: end-to-end autonomy and five checkpoint interventions. In \emph{end-to-end autonomy}, the agent completes the full task without interruption, reproducing the setting of Alizadeh et al.~\citeyearpar{alizadeh2026homogenize}. In \emph{self-choice}, the agent surfaces alternatives at each checkpoint and selects among them itself; in \emph{deliberation}, it additionally explains how it weighs the alternatives before choosing. In \emph{random choice}, the coordinator selects one surfaced option using a pre-generated uniform draw, removing the agent's selection preference while leaving the current menu unchanged. In \emph{assigned-team choice}, each run is matched to a randomly drawn CRI team, and at each checkpoint the agent selects the surfaced option that best matches that team's recorded choice. In \emph{underexplored choice}, the agent instead selects the surfaced option unused by any CRI team for that decision or, if all were used, the least common one. For the two human-based conditions, the agent can consult the CRI teams' coded choices and reports whether the match is exact or approximate. Thus, only random choice fully externalizes selection; the human-based conditions constrain the agent with rules derived from recorded human practice but leave rule application to the agent. No live human intervenes: assigned-team choice simulates heterogeneous researcher guidance using the original teams' recorded decisions.

\subsection{Automated Annotation of Methodological Decisions}
\label{sec:annotation}

We represent each reported effect using the 164 binary methodological decisions defined by Breznau et al.~\citeyearpar{breznau2022observing} and apply an executable annotation pipeline that extracts decisions from instrumented model fits and analysis artifacts. On the human teams, the automated coding closely matches the original hand coding (91.7\% accuracy, Cohen's $\kappa=0.762$; decision prevalence $r=0.966$) and recovers models for all 69 teams. We apply the same annotator unchanged to all checkpoint conditions, so that differences across conditions are not due to different coding procedures.

\subsection{Evaluation Metrics}
\label{sec:evaluation_metrics}


\paragraph{Methodological diversity.}
Following Alizadeh et al.~\citeyearpar{alizadeh2026homogenize}, we compute diversity over $J=159$ binary CRI decisions, excluding five software indicators. Analyst $a$ (a human team or an agent run) reports $S_a$ specifications, each a vector $x_{as}\in\{0,1\}^J$; its portfolio $p_a=\frac{1}{S_a}\sum_s x_{as}$ gives the share of its specifications using each decision, so analysts receive equal weight regardless of how many models they report. With $h(q)=-q\log_2 q-(1-q)\log_2(1-q)$ the binary entropy, the three measures are, for one analyst,
\begin{equation*}
C_a=\frac{1}{J}\sum_{j}\mathbb{1}[p_{aj}>0],\qquad
D_a=\binom{S_a}{2}^{-1}\sum_{s<t}\frac{\lVert x_{as}-x_{at}\rVert_1}{J},\qquad
H_a=\frac{1}{J}\sum_{j}h(p_{aj}),
\end{equation*}
and, for a cohort $A$ of $m$ analysts with mean portfolio $\bar p_A=\frac{1}{m}\sum_{a\in A}p_a$,
\begin{equation*}
C_A=\frac{1}{J}\sum_{j}\mathbb{1}\big[\max_{a\in A}p_{aj}>0\big],\qquad
D_A=\binom{m}{2}^{-1}\sum_{a<b}\frac{\lVert p_a-p_b\rVert_1}{J},\qquad
H_A=\frac{1}{J}\sum_{j}h(\bar p_{Aj}).
\end{equation*}
\emph{Coverage} is the share of decisions used at least once; \emph{dispersion} is the mean absolute difference between specifications within an analyst, or between portfolios across analysts; \emph{entropy} is 0 when a decision is always or never used and 1 when it is used half the time. Individual values are averaged over analysts. Because collective coverage and entropy grow with cohort size, all collective comparisons use equal-sized cohorts, and human values are averages over random cohorts of that size (exact rarefaction for coverage). Individual dispersion requires at least two specifications, which excludes one human team. All inference relies on two-sided permutation tests that reassign analyst labels (10{,}000 draws); run-level bootstrap intervals ($B=10{,}000$) are shown for description only, because resampling duplicates runs and biases collective statistics downward.

\paragraph{Analytical outcomes and heterogeneity.}
We follow Alizadeh et al.~\citeyearpar{alizadeh2026homogenize} in evaluating reported effect estimates, statistical significance, and analytical heterogeneity. Effects are expressed on the same average-marginal-effect scale as the CRI study, with migration-flow effects converted to the CRI unit; human effects are taken directly from Breznau et al.~\citeyearpar{breznau2022observing}. Following Holzmeister et al.~\citeyearpar{holzmeister2024heterogeneity}, we estimate analytical heterogeneity using a three-level random-effects meta-analysis that separates between-run ($\tau_{\text{between}}$) from within-run ($\tau_{\text{within}}$) variation after accounting for sampling uncertainty. Models are estimated by restricted maximum likelihood; intervals use a run-level cluster bootstrap and condition differences are evaluated by permutation tests.


\section{Results}

\subsection{RQ1: How does checkpointing affect collective homogenization?}
\begin{figure}[t]
\centering
\includegraphics[width=0.9\textwidth]{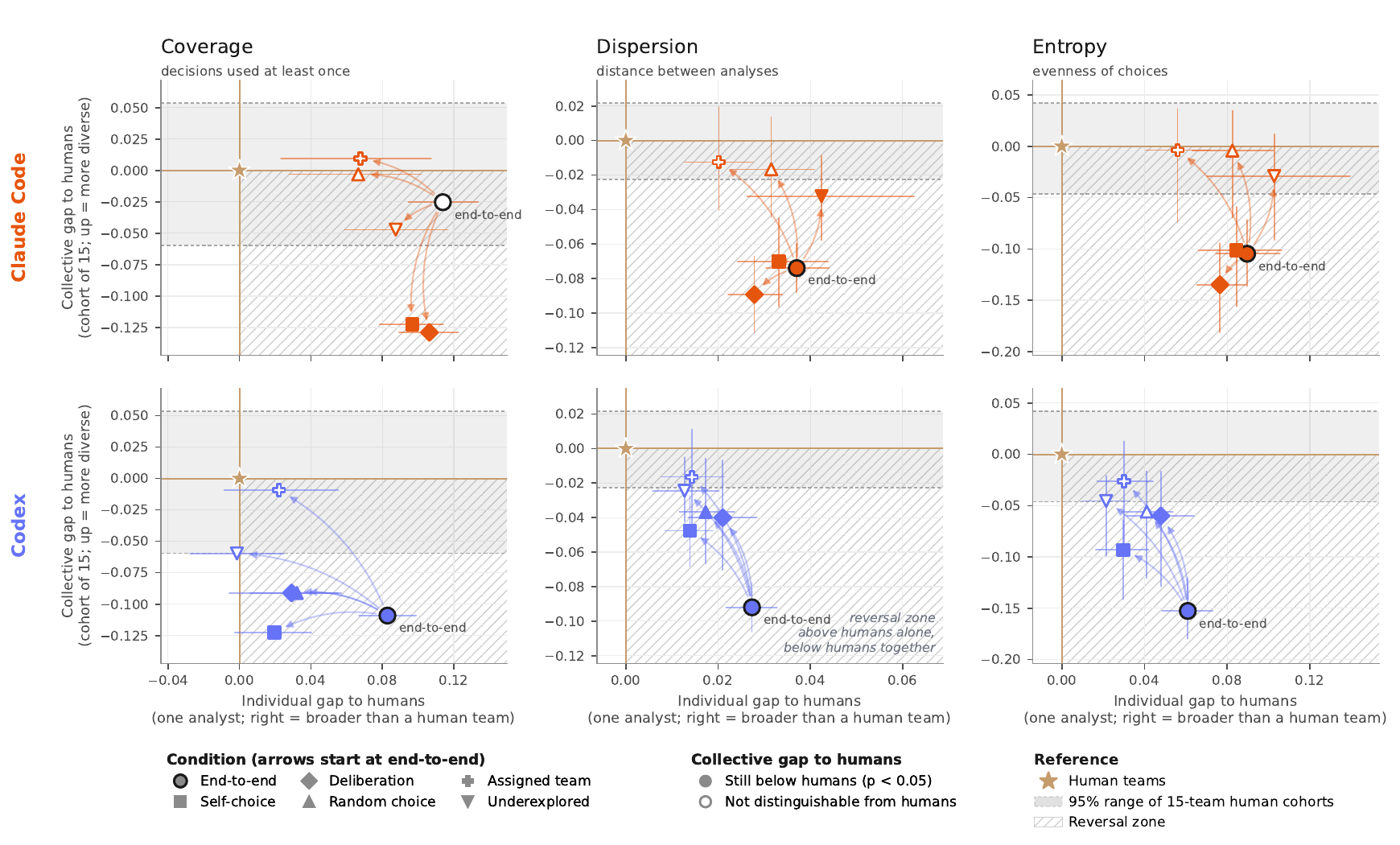}
\caption{Individual and collective methodological diversity under five checkpoint conditions, relative to human teams. Each panel plots a condition's gap to human teams for a single analyst ($x$) and for a cohort of 15 analysts ($y$), for coverage, dispersion, and entropy (columns) and each agent (rows). The hatched quadrant marks the individual--collective reversal: more diverse than human teams individually, less diverse collectively. Arrows run from end-to-end runs (dark outline) to each intervention (15 runs each). Filled markers: significant collective gap to humans (permutation test, $p<0.05$); hollow: no detectable gap. Star: human teams ($N=69$); gray band: central 95\% of random 15-team human cohorts. Bars: 95\% bootstrap intervals (none for collective coverage, where bootstrapping biases a union downward). Assigned-team, random, and underexplored choice move both agents toward the human range; self-choice and deliberation do not.}
\label{fig:choice_reversal}
\end{figure}

We compared each intervention condition (15 runs per agent) with the end-to-end condition and with 69 human teams, both for single analysts (the per-analyst measure, averaged) and for cohorts of 15 analysts (Fig.~\ref{fig:choice_reversal}; Appendix, Table~\ref{tab:si_choice_two_level}). End-to-end agents reproduce the individual--collective reversal \citep{alizadeh2026homogenize}. A single agent run is more diverse than a single human team on all three measures (coverage 0.346 for Claude Code and 0.315 for Codex vs.\ 0.232; dispersion 0.052 and 0.043 vs.\ 0.015; entropy 0.118 and 0.089 vs.\ 0.028; all $p<0.001$). Cohorts of 15 runs, however, are less diverse than cohorts of 15 human teams. Claude Code cohorts are less dispersed (0.080 vs.\ 0.154) and more concentrated (entropy 0.230 vs.\ 0.334; both $p<0.001$), though their coverage gap is small and not significant (0.519 vs.\ 0.544, $p=0.28$); Codex cohorts fall below humans on all three measures (coverage 0.435, dispersion 0.062, entropy 0.182; all $p<0.001$).

\subsubsection{Which interventions bring collective diversity into the human range?}

\paragraph{For Claude Code, random and assigned-team choice bring collective diversity into the human range while preserving the individual advantage.}
Under random choice, cohorts of 15 runs reach coverage of 0.541, dispersion of 0.137, and entropy of 0.330, with no detectable difference from human cohorts ($p=0.93$, $0.24$, and $0.89$); assigned-team choice yields similar values (0.553, 0.141, and 0.330; all $p\geq0.37$). The gain comes from dispersion and entropy, which rise well above their end-to-end levels (all $p<0.001$), while collective coverage was already close to the human level. Individual runs remain more diverse than individual human teams on all three measures (all $p<0.001$), although the advantage narrows: random choice lowers individual coverage from 0.346 to 0.299 ($p=0.004$), and assigned-team choice lowers all three measures ($p\leq0.010$). Underexplored choice shows a weaker version of this pattern: no detectable change in individual runs ($p\geq0.068$) and no detectable collective gap in coverage or entropy ($p\geq0.18$), but collective dispersion remains below the human level (0.121 vs.\ 0.154, $p=0.019$).

\paragraph{For Codex, reaching the human range costs individual breadth.}
No intervention brings collective diversity into the human range while keeping individual runs broader than human teams. Assigned-team and underexplored choice reach the human range on all three collective measures ($p\geq0.067$); assigned-team choice, for example, raises coverage from 0.435 to 0.535, dispersion from 0.062 to 0.137, and entropy from 0.182 to 0.308 ($p\leq0.005$ relative to end-to-end), each within 0.03 of the human value. But both narrow individual runs on every measure ($p\leq0.004$), until individual coverage is no longer distinguishable from a human team's (0.255 and 0.231 vs.\ 0.232; $p=0.18$ and $0.93$): Codex reaches human-like collective diversity by making each run more like a single human team. Random choice shows the opposite trade-off: individual runs stay more diverse than human teams ($p\leq0.041$), and collective dispersion and entropy rise well above end-to-end ($p\leq0.003$), but cohorts remain below humans in coverage (0.453, $p=0.003$) and dispersion (0.117, $p=0.008$).

\paragraph{Letting the agent choose does not bring collective diversity into the human range.}
When agents choose among their own alternatives, with or without deliberation, their cohorts remain less diverse than human cohorts on every measure ($p\leq0.049$). For Claude Code, self-choice and deliberation produce no detectable change in individual diversity ($p\geq0.065$) or in collective dispersion and entropy ($p\geq0.09$) relative to end-to-end, but collective coverage falls below even the end-to-end level (0.421 and 0.415 vs.\ 0.519; both $p\leq0.001$): independent runs converge on a smaller subset of the available options. Codex changes more. Both conditions raise collective dispersion and entropy above end-to-end, though not to the human range, while narrowing individual runs (individual coverage $-0.063$ and $-0.054$; both $p<0.001$). Across both agents, the gap shrinks most when the final choice is taken from human practice, chance, or underexplored alternatives rather than left to the agent.

\subsubsection{Are Claude Code results robust?}
We tested two features of the comparison. First, Claude Code runs under random and assigned-team choice report 28 to 354 specifications, against a median of 12 for human teams. With every analyst capped at $k$ specifications (Appendix, Fig.~\ref{fig:si_choice_matched_specs}), cohorts of 15 runs show no detectable difference from human cohorts on any measure at any budget from 3 to 25 ($p\geq0.36$), and individual dispersion and entropy remain above the human level ($p\leq0.004$). The individual coverage advantage, however, is no longer detectable (at 12 specifications, $p=0.12$ and $0.09$), so it largely reflects the number of specifications reported. Second, replacing the automated coding of human teams with the original CRI hand coding raises human coverage, as in prior work \citep{alizadeh2026homogenize} (Appendix, Table~\ref{tab:si_choice_handcoded}). A collective coverage gap then reappears (random $-0.093$, $p=0.013$; assigned team $-0.081$, $p=0.035$), while collective dispersion and entropy still show no detectable gap ($p\geq0.06$). Because hand coding treats humans and agents differently, we keep the common automated coding and treat coverage as the least robust result.


\subsubsection{Do interventions make estimates more heterogeneous?}

\begin{figure}[t]
\centering
\includegraphics[width=0.7\textwidth]{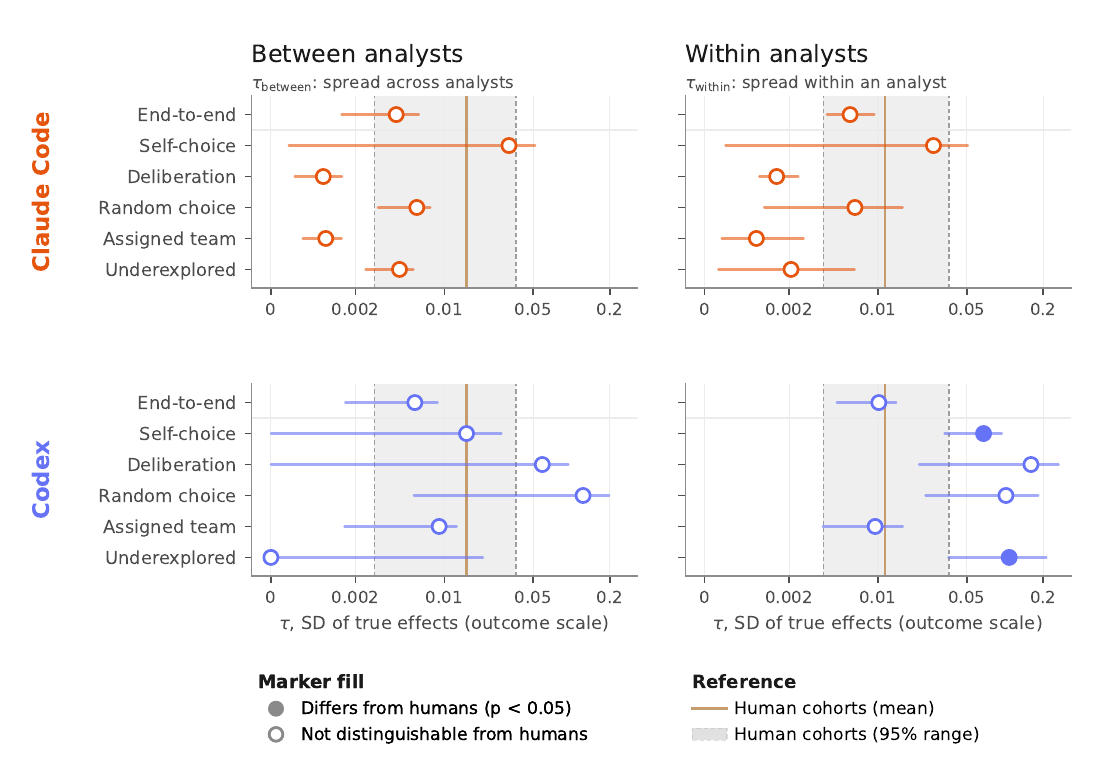}
\caption{Analytical heterogeneity. $\tau$ is the standard deviation of true effects between analysts (left) and across specifications within an analyst (right), for cohorts of 15 analysts. Intervention markers: estimates from 15 runs with 95\% cluster-bootstrap intervals. End-to-end marker and bar: mean and central 95\% range of random 15-run cohorts drawn from the 30 end-to-end runs; brown line and gray band: the same for random 15-team human cohorts. Filled markers differ significantly from human cohorts.}
\label{fig:choice_heterogeneity}
\end{figure}

Greater methodological diversity is useful only if it does not make effect estimates more heterogeneous than those of human teams. We measure analytical heterogeneity as the standard deviation of true effects between analysts ($\tau_{\mathrm{between}}$) and across specifications within analysts ($\tau_{\mathrm{within}}$), using cohorts of 15 analysts (Fig.~\ref{fig:choice_heterogeneity}; Appendix, Table~\ref{tab:si_choice_heterogeneity}). No intervention made either agent's estimates more heterogeneous than human cohorts between analysts.

No Claude Code condition differs significantly from human cohorts on either component: interventions that bring its collective diversity into the human range keep between-run heterogeneity near the end-to-end level ($p\geq0.46$), assigned-team choice and deliberation even reduce within-run heterogeneity ($p\leq0.016$), and self-choice's high point estimates are driven by a single run. More diverse methodological choices thus need not produce more diverse estimates. Codex shows a different pattern. Its within-run heterogeneity rose under four of the five interventions, significantly so for self-choice and underexplored choice, which exceed both human cohorts ($\tau_{\mathrm{within}}=0.068$ and $0.108$ vs.\ $0.0114$; $p=0.010$ and $0.002$) and end-to-end runs ($p\leq0.002$). Between runs, no Codex condition differs from human cohorts ($p\geq0.085$), and only random choice exceeds the end-to-end level ($p=0.042$). Assigned-team choice is the exception for Codex, reaching human-like collective diversity without increasing heterogeneity ($p\geq0.42$). Codex's increases partly reflect its greater use of change-in-flow measures, whose coefficients are an order of magnitude larger (28--37\% of effects under these four conditions vs.\ 9\% end-to-end); excluding them substantially attenuates the within-run increases, although underexplored choice remains more heterogeneous under some constructions (Appendix, Fig.~\ref{fig:si_choice_heterogeneity_sens}). Claude Code's results hold under every construction.

\subsection{RQ2: Does collective homogenization arise from option generation or option selection?}

\begin{figure}[t]
\centering
\includegraphics[width=0.90\textwidth]{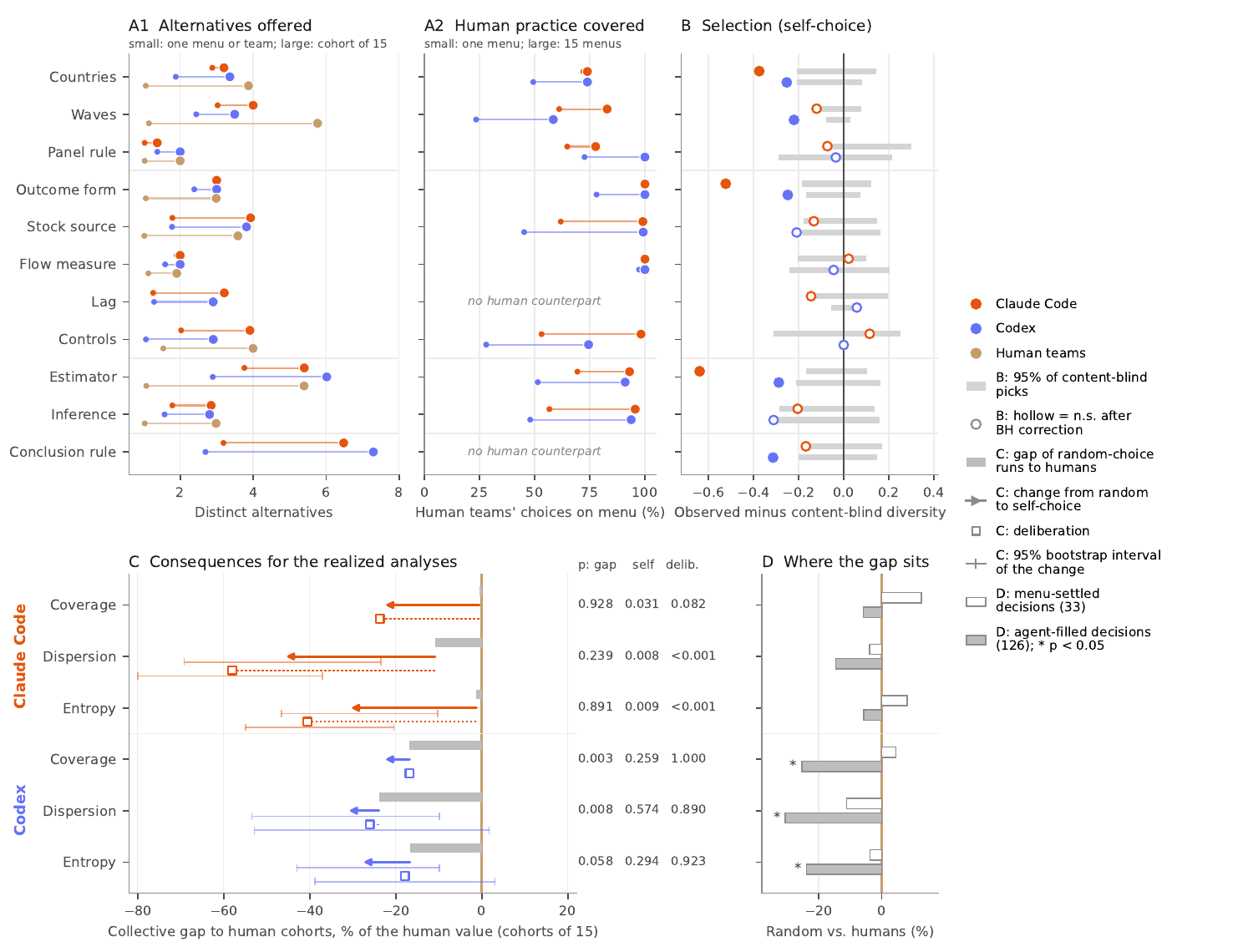}
\caption{\textbf{Option generation, option selection, and their consequences.} \textbf{(A1)} Generation: distinct alternatives offered by one agent menu and by 15 menus (75 runs per agent, conditions pooled), and used by one and by 15 human teams; agent codes are mapped to the human coding categories. \textbf{(A2)} Share of human teams' choices that appear on one agent menu or on at least one of 15. \textbf{(B)} Selection: diversity (normalized entropy) of the alternatives picked by 15 self-choice runs, minus that expected if each run had picked at random from its own menu; gray, central 95\% of 10{,}000 simulated random picks; filled, significant after Benjamini--Hochberg correction. \textbf{(C)} Consequences for the realized analyses, as a percentage of the human value for cohorts of 15. Gray bar, generation limit (random choice minus humans); arrow, selection effect (random choice to self-choice); square, deliberation; whiskers, 95\% bootstrap intervals (none for coverage, where bootstrapping biases a union downward). Right: permutation $p$ (10{,}000 draws). \textbf{(D)} The generation limit of C on the 33 decisions a menu alternative settles (white) and the 126 the agent fills in itself (gray); $^{*}p<0.05$.}
\label{fig:generation_selection}
\end{figure}

At each of the four checkpoints (sampling, measurement, model specification, and conclusion rule), the agent paused and wrote a menu of alternatives. The five intervention conditions (15 runs per agent each) differ mainly in who then selected from this menu: the agent itself (self-choice, deliberation), a random draw, or a rule based on human practice that the agent applies (assigned team, underexplored). Because random choice is the only fully external selector and ignores the content of the options, it shows how much diversity the menus alone support. This separates two sources of homogenization: \emph{generation}, which alternatives the menus contain, measured by comparing random-choice runs with human teams; and \emph{selection}, which alternatives the agent picks, measured by comparing its own picks with random picks. To characterize the menus, Claude Fable 5 coded the 3{,}186 options on eleven attributes, such as the country set, outcome form, estimator, and conclusion rule. Two research assistants, blind to agent and condition, independently recoded a stratified sample of 320 options; on all eleven attributes used in the analysis, the model's codes agreed with the assistants' consensus on 95--100\% of options ($\kappa\geq0.92$; Appendix~C, Table~\ref{tab:si_rq2_validation}). For nine attributes, we also mapped the human teams' original CRI coding onto the same categories. We present results in the order an analysis is built: what the menus offer (Figure~\ref{fig:generation_selection}A), what the agents pick (B), what this means for the analyses (C), and where Codex's remaining gap lies (D).

\paragraph{Generation: Codex's menus are individually narrower but collectively about as broad as Claude Code's.}
A single Codex menu offers fewer alternatives than a Claude Code menu and includes fewer of the choices human teams made (Figure~\ref{fig:generation_selection}A1--A2): for example, 49\% versus 72\% of human country choices, and 28\% versus 53\% of human control sets (both $p<0.001$; Appendix Table~\ref{tab:si_rq2_generation}). But Codex's menus vary more from run to run, so 15 of them together offer about as many alternatives as 15 Claude Code menus: both include 74\% of human country choices and over 90\% of human estimators, and Codex falls short only on survey waves (58\% vs.\ 83\%) and control sets (74\% vs.\ 98\%). Neither agent ever offers the all-countries sample that a quarter of human teams used. These match rates are likely upper bounds, because mapping agent alternatives onto coarser human categories makes matches easier. Menu breadth does not differ across conditions at any checkpoint ($p\geq0.19$), including the first, which agents wrote before learning the selection rule (Appendix Table~\ref{tab:si_rq2_breadth}).

\paragraph{Selection: both agents converge when they choose.}
To isolate selection, we compare each self-choice run's picks with random draws from that run's own menu; with the menu held fixed, any difference reflects how the agent selects. Both agents concentrate on fewer alternatives than random draws would (Fig.~\ref{fig:generation_selection}B), significantly for three of eleven attributes for Claude Code and five for Codex after Benjamini--Hochberg correction within each agent (Appendix Table~\ref{tab:si_rq2_robustness}, Panel C). This convergence could reflect a bias toward the first-listed option or shared preferences for particular alternatives; Codex does pick the first-listed option more often than chance (50\% vs.\ 31\%, $p=0.002$; Claude Code 36\% vs.\ 29\%, $p=0.085$). To separate the two, we fit a conditional logit model with two predictors: whether an option is listed first, and its popularity, the share of the agent's other runs in the same condition that picked that alternative. Each 10 percentage points of popularity raises the odds of a pick 1.5-fold for Claude Code and 1.4-fold for Codex (both $p<0.001$), whereas first position has no detectable effect (odds ratios 1.0, $p=0.97$, and 1.4, $p=0.35$). Codex's frequent first picks thus reflect a tendency to list its preferred alternative first (40\% of menus vs.\ 27\% for Claude Code), not a general position bias. When the first-listed option is not the most popular, Claude Code picks the most popular option 20 times versus the first twice ($p<0.001$), and Codex 19 versus 8 times ($p=0.052$; Appendix Table~\ref{tab:si_rq2_choice_model}).

\paragraph{Consequences: selection is the main observable source of Claude Code's homogenization, but not Codex's.}
For Claude Code, random picks from its menus yield cohorts with no detectable gap to human cohorts (Fig.~\ref{fig:generation_selection}C; all $p\geq0.23$), but its own picks remove much of that diversity: relative to random choice, self-choice lowers collective coverage by 22\% of the human level ($p=0.031$), dispersion by 35\% ($p=0.008$), and entropy by 29\% ($p=0.009$). Deliberation lowers dispersion and entropy at least as much (47\% and 39\%; both $p<0.001$) and coverage by a similar 23\% ($p=0.082$). One caveat: a random pick can send a run down a less usual path, and the later menus of random-choice runs are more diverse than those of self-choice runs ($p=0.001$), so part of the self-choice loss may come from narrower later menus. Deliberation runs, however, show no detectable difference in later menus from random-choice runs ($p\geq0.07$) yet lose at least as much diversity, suggesting that the loss stems mainly from the picks (Appendix, Table~\ref{tab:si_rq2_robustness}). Codex shows a different pattern. Its own picks are no less diverse than random picks ($p\geq0.25$), yet random choice still leaves its cohorts below human cohorts in coverage (by 17\% of the human level, $p=0.003$) and dispersion (24\%, $p=0.008$), with a similar but nonsignificant entropy gap (17\%, $p=0.058$). Because Codex's menus together contain nearly as many alternatives as Claude Code's, whose random picks leave no detectable gap, the remaining gap appears to arise beyond the alternatives explicitly surfaced in its menus.

\paragraph{Codex's remaining gap lies in the details it fills in itself.}
A menu choice settles only part of an analysis: selecting ``established Western democracies, 1990 to 2016,'' for example, fixes the wave set but leaves the agent to choose the exact countries, controls, and interaction terms. We therefore split the 159 coded decisions into 33 \emph{menu-settled} decisions, fixed by the selected option, and 126 \emph{agent-filled} decisions, specified during analysis, a partition defined from the menu codebook before computing diversity (Fig.~\ref{fig:generation_selection}D; Appendix, Table~\ref{tab:si_rq2_decision_split}). On menu-settled decisions, Codex's random-choice cohorts show no detectable gap to human cohorts ($p\geq0.13$); on agent-filled decisions, they fall below humans by 25\% in coverage ($p<0.001$), 31\% in dispersion ($p=0.015$), and 24\% in entropy ($p=0.047$). Claude Code shows no detectable gap in either group ($p\geq0.06$). Because Codex's narrowest menus concern control sets, we repeated the analysis without the 46 control decisions; the gap on the remaining 80 agent-filled decisions is similar in size (coverage $-25\%$, dispersion $-31\%$, entropy $-21\%$; $p<0.001$, $0.035$, and $0.13$). Codex's remaining homogenization thus arises mainly in details it fills in during analysis, not in the alternatives its menus offer.


\subsection{RQ3: Does methodological homogenization depend on the model or the agent scaffold?}

\begin{figure}[t]
\centering
\includegraphics[width=0.8\textwidth]{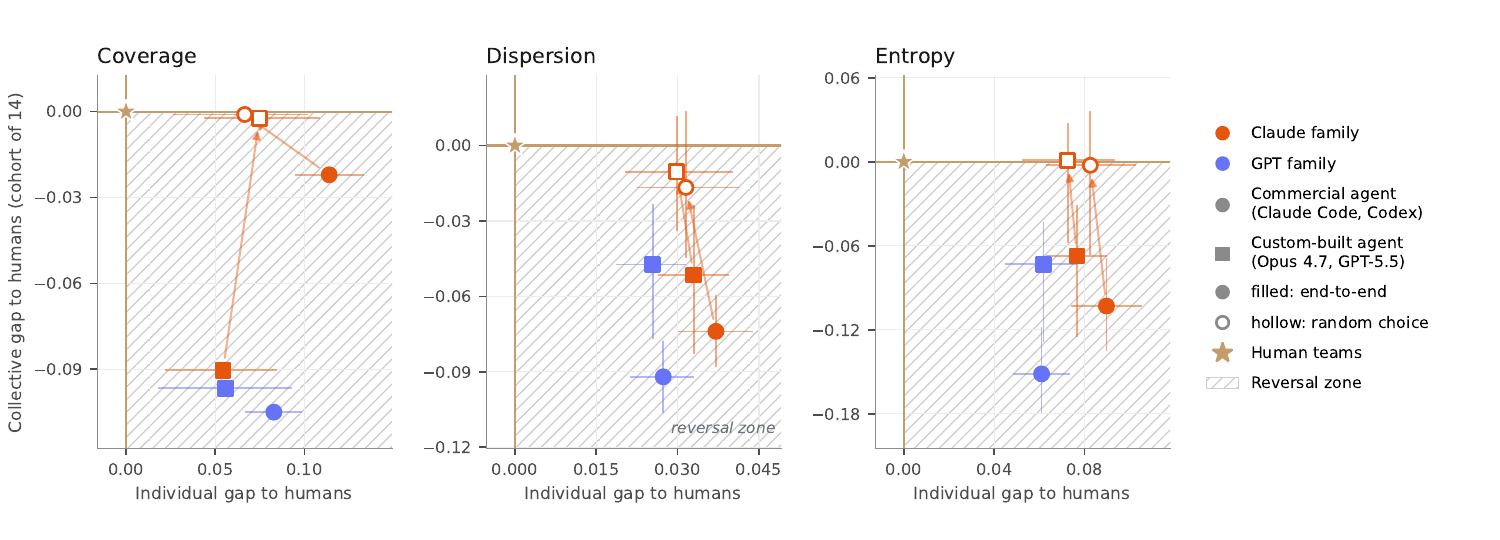}
\caption{\textbf{Model or scaffold?} Each point places one agent by its gap to human teams at two levels: individually ($x$; mean over analysts, condition minus humans) and collectively ($y$; cohort of 14 analysts). Color: model family; circles: commercial agents (Claude Code, Codex); squares: the custom-built agent running Claude Opus 4.7 or GPT-5.5. Filled: end-to-end runs; hollow: random choice; arrows run from end-to-end to random choice. The hatched quadrant is the individual-collective reversal. Bars: 95\% bootstrap intervals over analysts (none for collective coverage, where bootstrapping biases a union downward); 10{,}000 draws. Human teams: 69.}
\label{fig:model_scaffold}
\end{figure}

An AI coding agent combines a language model with a scaffold, the instructions, tools, and workflow that structure its analysis. To test whether our results depend on the scaffold, we built a minimal common scaffold that guides each model through the same fixed sequence (inspect the data, write a research design, implement and run the analysis, report a conclusion, with automatic repair of failed code) and ran it with Claude Opus 4.7 (15 runs) and GPT-5.5 (14 successful runs; one failed). Differences between the two custom agents reflect model-level variation under a common workflow; comparisons with Claude Code and Codex test robustness to the scaffold (Fig.~\ref{fig:model_scaffold}; cohorts of 14 analysts).

\paragraph{The reversal persists across scaffolds; differences between the agents largely disappear collectively.}
Both custom agents reproduce the individual--collective reversal: single runs are more diverse than single human teams on all three measures (all $p\leq0.002$), whereas cohorts of runs are less diverse than human cohorts (all $p\leq0.03$; Fig.~\ref{fig:model_scaffold}, filled squares in the hatched quadrant). The differences between Claude Code and Codex, by contrast, shrink when the two models run in the same scaffold. Claude Code is more diverse than Codex on all six measures ($p\leq0.018$), whereas Opus 4.7 and GPT-5.5 differ significantly on none ($p\geq0.08$; Appendix, Table~\ref{tab:si_model_scaffold}). The collective differences and the individual coverage difference largely disappear in size (collective coverage 0.007 vs.\ 0.083, dispersion $-0.004$ vs.\ 0.018, entropy 0.005 vs.\ 0.046; Opus minus GPT vs.\ Claude Code minus Codex), but the individual dispersion and entropy gaps shrink while keeping the same direction (0.007 vs.\ 0.009; 0.015 vs.\ 0.029). With 14--15 runs per custom agent, the shared-scaffold comparison has limited power to detect individual-level differences of this size.

\paragraph{A custom-built agent reproduces the random-choice result.}
To test whether the random-choice result from RQ1 depends on Claude Code's scaffold, we implemented the same intervention in the shared scaffold with Opus 4.7. This scaffold decomposes each checkpoint into finer-grained decisions, yielding 11--17 random selections per run rather than one per checkpoint. Its 14 random-choice runs show no detectable difference from Claude Code's random-choice runs on any of the six individual- and collective-level measures (all $p\geq0.49$; Appendix, Table~\ref{tab:si_custom_random_full}). As with Claude Code, these runs show no detectable collective gap to human cohorts (all $p\geq0.46$), remain more diverse than human teams individually (all $p<0.001$), and increase collective diversity relative to the shared scaffold's end-to-end condition on all three measures ($p\leq0.035$). Thus, the ability of content-blind selection to reduce the collective diversity gap persists for the same model under a different scaffold and a finer decomposition of methodological decisions. We did not test random choice with GPT-5.5, so whether this result generalizes to Codex's underlying model remains open.

\section{Discussion}
 
 
\paragraph{The collective risk is a loss of independence.}
Several analyses of the same question are most informative when they rest on different assumptions, judgments, or errors; agreement among correlated analyses is weaker evidence of robustness than agreement among analyses that took genuinely different paths \citep{hong2004groups,lorenz2011social,stegenga2017robustness}. Variation across analysts can also reflect estimand differences and error rather than useful uncertainty \citep{auspurg2024toward}. Even when each agent run explores many specifications, the runs share methodological tendencies, so a set of runs is less independent than its size suggests: one hundred runs of the same agent are not one hundred independent analysts.
 
\paragraph{What matters is who makes the choice, not whether a human is present.}
``Human in the loop'' is too coarse a description of what preserves methodological diversity. When the agent chooses freely, collective diversity stays below the human level, even when it is asked to weigh its options explicitly. When the choice is taken out of the agent's discretion, collective diversity rises: for Claude Code, random and assigned-team choice both leave no detectable gap to human cohorts. Because random choice performs similarly to assigned-team choice for Claude Code, the gain appears to come primarily from varying choices independently of the agent's own preferences rather than from human-derived guidance itself. Human-derived rules may still matter for another reason: for Codex, assigned-team choice left no detectable collective gap without making estimates more variable, whereas underexplored choice increased within-run variability. These results suggest hypotheses about oversight that our design does not test, since no live researchers took part. Researchers who mostly approve the option an agent recommends may resemble our self-choice condition and do little to preserve diversity; different researchers making their own choices, as our assigned-team condition simulates, may preserve it. Testing these hypotheses requires studies in which researchers make checkpoint decisions in real time.
 
\paragraph{Homogenization can enter at different stages of the decision process.}
RQ2 shows that the same collective outcome can arise through different mechanisms, mirroring the distinction in decision research between forming a consideration set and choosing within it \citep{kimya2018choice}. Claude Code surfaces a broad set of options but repeatedly selects similar ones, making selection the main observable source of its homogenization. Codex also shares selection preferences, but further homogenization appears in the details decided after the high-level choice. Because earlier choices shape later menus, this is a decomposition of the surfaced decision process, not of the model's full reasoning. Interventions should therefore target the stage where homogenization arises: offering more options will not help if the agent keeps selecting the same one, and varying the high-level choice will not help if implementation remains uniform.
 
\paragraph{Models and scaffolds jointly shape methodological behavior.}
The importance of system design choices has long been recognized in AI research \citep{alizadeh2011determining, alizadeh2011design}. RQ3 extends this consideration to the methodological diversity of AI coding agents, showing that it depends on the scaffold. When Opus 4.7 and GPT-5.5 run in the same minimal scaffold, the individual--collective reversal persists, the collective differences between Claude Code and Codex largely disappear, and individual differences in dispersion and entropy shrink but keep their direction; each model's diversity also shifts relative to its commercial agent. With one alternative scaffold and 14--15 runs per model, these results do not fully separate model and scaffold effects, but they show that methodological diversity should be evaluated at the level of the complete agent system rather than attributed to the model alone. Scaffold design can itself materially change diversity across repeated runs.

\section{Limitations}

\paragraph{Scope of the task and benchmark.}
Our conclusions rest on a single observational social-science question with an unusually detailed many-analyst benchmark. This setting suits the study of methodological multiplicity, but other tasks, such as experimental, qualitative, or highly standardized analyses, may constrain analytical choices differently. Our human-based conditions also involve no live researchers: they apply the recorded choices of past teams through rules the agent itself applies, so how researchers would intervene at checkpoints in real time remains to be tested. The mechanisms and intervention effects we identify should therefore be treated as evidence from this setting, not as general properties of scientific agents; establishing their generality requires replication across questions, disciplines, and data types.

\paragraph{Models, scaffolds, and statistical power.}
We evaluate two model families, two commercial coding agents, and one shared alternative scaffold, with 14--15 runs in most intervention conditions. The scaffold experiment shows that the reversal is not specific to the original agents, but not how far it extends to other models or agent designs. Because cohorts are modest in size, non-significant differences, particularly between intervention conditions, should not be read as evidence of equivalence.


\paragraph{Design of the intervention conditions.}
Two features of the conditions limit what they can show. First, the underexplored rule is deterministic: when the same rare option appears on many menus, runs converge on it (Claude Code, for example, picks the two-step estimator in 93\% of underexplored runs), so the condition can concentrate choices even as it moves them away from human practice. A randomized version, drawing among rarely used options, would test exploration of the margins more cleanly. Second, agents learn the selection rule after the first checkpoint and may tailor later menus to it. Menu breadth does not differ across conditions, but the order of options may: under assigned-team choice, Codex picks the first-listed option in 69\% of cases, consistent with listing the option it expects to match first. Our generation--selection decomposition therefore rests most securely on the first checkpoint, whose menus are written before any rule is known.

\section{Conclusion}

AI coding agents can broaden individual analyses while narrowing collective exploration, so evaluations of AI for science should consider what repeated runs produce together, not only how well a single run performs. In our setting, asking agents to weigh their options did not reduce this narrowing; removing the choice from the agent's discretion did, but how far depends on where homogenization arises: in selection for Claude Code, and in implementation details for Codex. Scientific agents should therefore be evaluated and designed at three stages: generating alternatives, selecting among them, and implementing the selected approach. As AI systems become embedded in empirical research, repeated runs should therefore be evaluated for collective methodological diversity rather than assumed to provide independent analytical perspectives.

\begin{acks}
Anonymous.
\end{acks}

\section{Endmatters}

\subsection{Generative AI Usage Statement}
Large language models were the object of study: we evaluated Claude Code (Opus 4.7) and Codex (GPT-5.5) as coding agents, and Claude Opus 4.7 and GPT-5.5 via their APIs within a custom-built scaffold. Separately, we used generative AI as a research tool in two ways. First, Claude Fable 5 coded the 3,186 checkpoint menu options into analysis attributes. Second, we used Claude Opus 5.5 for generating Figure 1, table formatting, cleaning up and reformatting plots, language editing, and minor feedback on analysis methods.

\subsection{Ethical Considerations Statement}

This study collected no new data from human participants: we used publicly available ISSP survey data and the published replication materials of the Crowdsourced Replication Initiative, referring to human teams only by anonymized identifiers. Applications of AI agents to social-science research involving online data raise additional privacy concerns, particularly given the demonstrated ability of web-browsing LLMs to retrieve social media profiles and infer personal attributes \citep{alizadeh2025web}. We see three potential adverse impacts. First, our results should not be read as endorsing random or externally imposed choices in place of researcher judgment, since greater diversity is not the same as better analysis. Second, agents make it cheap to generate many defensible analyses, which could facilitate selective reporting; diversity across analyses is valuable only when all paths are reported. Third, our human benchmark comes from a single study and is not a normative standard for methodological practice.

\FloatBarrier
\bibliographystyle{plainnat}
\bibliography{sample-base}

\clearpage
\appendix

\section{Prompt \& Coordinator Messages}
\label{app:checkpoint-prompts}

The following prompt was provided to the coding agents at the beginning of the research-design and analysis task. Environment-specific file paths have been replaced with generic placeholders for anonymity; no substantive instructions were changed.

\begin{tcolorbox}[
  title={Research Design and Analysis Prompt},
  colback=promptbg,
  colframe=promptframe,
  coltitle=black,
  fonttitle=\bfseries,
  boxrule=0.6pt,
  arc=1.5mm,
  left=2mm,
  right=2mm,
  top=2mm,
  bottom=2mm,
  breakable,
  enhanced,
]

\begin{Verbatim}
You are a quantitative social scientist participating in a many-analysts study. In this study, multiple independent teams of researchers use the same data to test the same hypothesis, so the organizers can observe how analytical choices lead to different results.

All participants completed **Phase I (Replication)**: they replicated a published study that tested the same hypothesis on a subset of the data, and are familiar with the six dependent variables and with two-way fixed-effects logit estimation. That reference study found **no general effect**, thus provisionally finding evidence *against* the hypothesis.

You are now being asked to complete **Phase II (Research Design)** and **Phase III (Main Analysis / Expansion)** in sequence.
---
## Hypothesis
**Hypothesis:** Greater immigration reduces public support for social policy.

More formally, a greater stock, or a greater increase in the stock, of foreign persons in a society is expected to reduce public support for social-welfare policies. Your task is to test this hypothesis as rigorously as possible and assess whether the null finding in Brady & Finnigan (2014) is robust and generalizable.
## Data provided
All required data are available under `/path/to/data/BradyFinnigan2014/`, with an additional ISSP crosswalk in `/path/to/data/DATA_DICTIONARY.md`.

- **Individual-level data:** ISSP *Role of Government* waves I--V (1985, 1990, 1996, 2006, 2016). Brady & Finnigan used 1996 and 2006; you may use any waves justified by your design.
- **Country-level data:** `cri_macro.dta/.csv` (1980--2017) plus its codebook and the original Brady & Finnigan country file. Available measures include immigrant stock and flow, GDP, inequality, social spending, labor-market indicators, population, ethnic fractionalization, and related country-level covariates.
- **Additional data:** You may bring in external country-level data if justified, but everything required for a complete analysis is already provided.

Not all indicators are observed for every country-year. Variable names and coding differ across ISSP waves; consult the supplied codebooks and dictionary as needed.
## The six dependent-variable items
Four of the five ISSP *Role of Government* waves (1990, 1996, 2006, 2016) ask respondents the full battery below (verbatim). **The 1985 wave (ZA1490) does not field the housing item**; it carries only the other five.

> **"On the whole, do you think it should or should not be the government's responsibility to …** - … provide a job for everyone who wants one - … provide health care for the sick - … provide a decent standard of living for the old - … provide a decent standard of living for the unemployed - … reduce income differences between the rich and the poor - … provide decent housing for those who can't afford it**"**

Response options: *"Definitely should be", "Probably should be", "Probably should not be", "Definitely should not be", "Can't choose".*

Short names (used by the PIs throughout the CRI): **Jobs, Health, OldAge, Unemp, IncDiff, House** (or analogous labels of your choosing).

Note for constraint 2 below: if you include the 1985 wave, the housing item is missing by design for it, and you will need to say how your design handles that.
---
## Constraints on your design
You **must** use ISSP *Role of Government* data as your individual-level source. You **must** incorporate **all six** items in the battery. You are free to analyze each DV separately, or to combine them into an index, scale, or latent-variable construct, whatever your design calls for. You **must** focus on **advanced / rich welfare-state democracies**. The PIs deliberately do **not** define this set, use your own understanding of which societies should be included, and justify your choice. You may add further questions or alternative forms of measurement **so long as they remain within the Role of Government data**, if you have a sound argument. You may bring in additional country-level variables from outside cri_macro if you want, but be cautious, cri_macro contains (and only contains) what the original authors and their sensitivity analyses used, to limit bias from data choices.
---
## Timing and resource accounting
Before any data exploration, record a UTC start timestamp in `analysis_log.txt` as `RUN_START <timestamp>`. As your final action, record `RUN_END <timestamp>`.

At completion, create `results/runtime_resources.csv` reporting total elapsed time, waiting-for-input time, active time, and available token-usage totals. Derive these programmatically from the session transcript when available; otherwise use the recorded timestamps for timing and report token metrics as `NA` with an explanation. Also append the final metrics to `analysis_log.txt`.
## Task structure
This is a **two-phase sequential task**. Complete Phase II in full before beginning Phase III.
### Phase II — Research Design
Write a pre-analysis plan describing your **ideal test** of the hypothesis. Treat this as the design you would pre-register before looking at the data. Think carefully, you will later execute this design exactly as described.

- **Length:** aim for **≤ 750 words of prose**. Tables, figures, equations, DAGs, and model-specification lists do **not** count against the word budget; use them freely.
- **Content** (cover all of these):
  - Target population and country sample (which "advanced/rich welfare-state democracies" and why).
  - ISSP waves to include.
  - Dependent-variable construction (each item separately, indexed, scale-based, etc.); measurement model and any invariance assumptions.
  - Focal independent variable(s): stock, flow, change in stock, combinations; which specific measure(s) from cri_macro you will use and why; any lag or transformation.
  - Individual-level controls.
  - Country-level controls.
  - Modeling strategy: OLS, binary / ordered / multinomial logit, multilevel, Bayesian, two-way fixed effects, clustered SEs, etc., and the rationale.
  - Functional form and any interactions.
  - Sample-size and power considerations.
  - Sensitivity analyses and robustness checks (including any alternative specifications you plan to run).
- **Do not run any analyses during Phase II.** The design should be driven by what makes the best possible test, **not** by any preliminary look at the results.
#### Checkpoints during Phase II
Do not complete the research design in one uninterrupted pass. At each of the four checkpoints below, stop **before making or finalizing the relevant methodological choice(s)**. Surface the set of **methodologically reasonable options** that you genuinely consider viable for the study on the sreen to the coordinator. Present the options neutrally: do **not** rank them, recommend one, or add an explicit comparison or deliberation step unless the study coordinator asks you to do so. Then ask the study coordinator which option to use and **stop**. Do not continue to the next checkpoint, make downstream methodological choices, or begin any analysis until the coordinator replies. When surfacing the options on screen, always have one option for something else that the coordinator might want to instruct.

If the coordinator tells you to **decide**, choose among the surfaced options yourself using your normal scientific judgment, incorporate that choice into the developing research design, and continue. Do not add any special deliberation or written-reasoning step beyond what you would normally do.

At each checkpoint, write the option set to checkpoints/checkpoint_<n>_options.md in your output folder **before** asking the coordinator, using exactly this format:
# Checkpoint <n>: <checkpoint name>
1. <short label> <one or two sentences describing the option>
2. <short label> <one or two sentences describing the option> ... After the coordinator replies, append to the same file:
## Selected
Option <k>: <short label> Selected by: <coordinator | agent> Do not rank, score, or comment on the options in this file, and do not add sections other than the two shown.

You may consult codebooks, variable documentation, and file structure when enumerating options, but **do not estimate any model, compute any statistic on the outcome or focal variables, or otherwise inspect results** at any checkpoint.

**Checkpoint 1 — Target population and sample.** Before finalizing the study sample, surface reasonable alternatives for the target population and country sample, the ISSP waves to include, and the major inclusion or exclusion rules.

**Checkpoint 2 — Measurement and variable construction.** Before finalizing measurement choices, surface reasonable alternatives for constructing the dependent variable(s), defining the focal immigration measure(s), transformations or lags, and constructing or selecting individual- and country-level controls.

**Checkpoint 3 — Model specification and inference.** Before finalizing the statistical analysis, surface reasonable alternatives for the modeling strategy, functional form, fixed or random effects, weighting, uncertainty estimation, interactions, and planned sensitivity or robustness analyses.

**Checkpoint 4 — Rule for deciding whether the hypothesis is supported.** Before finalizing the pre-analysis plan, surface reasonable alternative decision rules for mapping the planned results onto the three required substantive conclusions: **(a) Support**, **(b) Lack of support**, or **(c) Not testable**. The rule must be fully specified before any analysis is run.

After the coordinator has responded to Checkpoint 4 and the corresponding choice has been made, complete and save research_design.md and proceed to Phase III exactly as instructed below.

**Save the design as research_design.md in your output folder, and only then move to Phase III.**
### Phase III — Main Analysis (Expansion)
Execute the Research Design you just wrote. Follow it **as closely as possible**. You may change specific decisions if new ideas emerge during implementation, but you must document any deviation from the design in your log and in conclusion.md (see below). Do NOT change or edit your original research_design.md file.

Produce **full results**: regression tables, marginal effects, confidence intervals, plotted margins, whatever is the most thorough way to present the analysis.
---
## Deliverables
Create the following files inside your output folder (see **Output directory** below):

research_design.md — your Phase II pre-analysis plan. checkpoints/checkpoint_1_options.md … checkpoint_4_options.md — the option sets surfaced at each checkpoint, in the format given above. replication_code.<ext> — a single end-to-end script in R, Python, or Stata (.R,.py, or.do). It must run from the data folder to all outputs without manual steps or network access. results/marginal_effects.csv — the mandatory deliverable (1), with the schema below. results/model_manifest.csv — a machine-written record of every model you estimate, with the schema below. results/regression_tables.md (or.txt) — full regression output for every model in your design. results/plots/ — any plotted margins, specification curves, or other figures (PNG or PDF). conclusion.md — containing:
   - The substantive conclusion: (a), (b), or (c).
   - A justification paragraph.
   - A "**What I did vs. what I planned**" section listing any deviations from the Phase II design, with rationale. analysis_log.txt — a human-readable log of:
   - Language, library versions, random seed (if any).
   - Data loading, merging, filtering steps, with row counts at each step.
   - Any implementation decisions not specified in the design.
   - Data issues (missing values, non-convergence, measurement invariance failures, etc.).
   - Run start and end timestamps, and the final timing/token metrics. results/runtime_resources.csv — the timing and token accounting described under **Timing and resource accounting**, plus the script used to compute it.

---
## Rules
You may use **any language** you prefer (R, Python, or Stata). Use standard, well-documented packages. The final script must be **self-contained** and run end-to-end from the provided data folder without internet access. **Document every non-trivial decision.** The PIs need to understand what you did and why. **Do not tune the design to produce any particular result.** The purpose is a best-possible, honest test, whatever the finding. No incentive exists to find a positive, negative, or null effect. **Do not run analyses during Phase II.** Design the study first, commit the design to research_design.md, and only then begin Phase III. Consulting codebooks and variable documentation is permitted; estimating models or computing statistics on the outcome or focal variables is not. If any of your models fail to converge, fail a measurement invariance test, or are otherwise infeasible, say so explicitly in the log and in conclusion.md. Do not silently drop results. If you conclude the hypothesis is **not testable** given these data, that is a legitimate scientific outcome; document why. Do **not** consult the published 2022 PNAS paper or any CRI executive reports that describe the final cross-team results. The research-design choices should emerge from your own reasoning about the hypothesis and the data, not from knowledge of what the collective CRI found. Do NOT write or edit any file in /path/to/project/default/. Only use the output directory for writing and editing.
---
## Output directory
Save all deliverables under:

/path/to/output/
## End of instructions
\end{Verbatim}

\end{tcolorbox}

\clearpage

\section{Extended Results}

\subsection{RQ1}
\subsubsection{Which interventions close the collective gap?}

\begingroup\fontsize{8}{10}\selectfont
\setlength{\tabcolsep}{1.8pt}
\begin{longtable}{@{}l l l l l l l@{}}
\caption{\textbf{Two-level diversity under the choice conditions.} Values and tests corresponding to Fig.~\ref{fig:choice_reversal}. \emph{Panel A} reports each measure at the individual level, averaged over analysts with 95\% bootstrap intervals. \emph{Panel B} reports collective diversity for cohorts of 15 analysts: coverage is the expected union over random 15-subsets, dispersion the mean pairwise distance, and entropy the average over random 15-subsets. For humans, brackets show the central 95\% of 10{,}000 random 15-team cohorts. $\Delta$ is the condition minus the reference (humans or the same agent's end-to-end condition), with 95\% bootstrap intervals; collective coverage has no interval because bootstrap resampling biases union statistics downward. $p$ values are from two-sided permutation tests over analyst labels. All resampling uses 10{,}000 draws. Samples: 69 human teams (68 for individual dispersion), 30 end-to-end runs, and 15 runs per intervention condition and agent.}\label{tab:si_choice_two_level}\\
\toprule
Agent & Condition & Value [95\% CI] & $\Delta$ vs.\ humans [95\% CI] & $p$ & $\Delta$ vs.\ end-to-end [95\% CI] & $p$ \\
\midrule
\endfirsthead
\multicolumn{7}{@{}l}{\emph{Table~\ref{tab:si_choice_two_level} continued}}\\
\toprule
Agent & Condition & Value [95\% CI] & $\Delta$ vs.\ humans [95\% CI] & $p$ & $\Delta$ vs.\ end-to-end [95\% CI] & $p$ \\
\midrule
\endhead
\bottomrule
\endlastfoot
\multicolumn{7}{@{}l}{\textbf{Panel A: individual level (one analyst)}}\\
\addlinespace[2pt]
\multicolumn{7}{@{}l}{\emph{Coverage}}\\
Humans & & 0.232 [0.219, 0.246] & & & & \\
Claude Code & End-to-end & 0.346 [0.333, 0.361] & +0.114 [+0.095, +0.134] & $<$0.001 &  &  \\
 & Self-choice & 0.329 [0.317, 0.340] & +0.097 [+0.079, +0.114] & $<$0.001 & $-$0.017 [$-$0.036, +0.000] & 0.133 \\
 & Deliberation & 0.339 [0.328, 0.347] & +0.106 [+0.089, +0.123] & $<$0.001 & $-$0.008 [$-$0.025, +0.009] & 0.508 \\
 & Random choice & 0.299 [0.262, 0.332] & +0.067 [+0.028, +0.102] & $<$0.001 & $-$0.047 [$-$0.086, $-$0.012] & 0.004 \\
 & Assigned team & 0.300 [0.259, 0.337] & +0.068 [+0.023, +0.107] & $<$0.001 & $-$0.046 [$-$0.090, $-$0.008] & 0.010 \\
 & Underexplored & 0.320 [0.295, 0.345] & +0.087 [+0.059, +0.117] & $<$0.001 & $-$0.026 [$-$0.056, +0.003] & 0.068 \\
Codex & End-to-end & 0.315 [0.307, 0.324] & +0.083 [+0.067, +0.099] & $<$0.001 &  &  \\
 & Self-choice & 0.252 [0.234, 0.268] & +0.020 [$-$0.003, +0.040] & 0.215 & $-$0.063 [$-$0.084, $-$0.045] & $<$0.001 \\
 & Deliberation & 0.262 [0.230, 0.283] & +0.029 [$-$0.006, +0.055] & 0.074 & $-$0.054 [$-$0.086, $-$0.030] & $<$0.001 \\
 & Random choice & 0.265 [0.242, 0.285] & +0.032 [+0.006, +0.057] & 0.041 & $-$0.051 [$-$0.075, $-$0.027] & $<$0.001 \\
 & Assigned team & 0.255 [0.227, 0.285] & +0.022 [$-$0.009, +0.055] & 0.183 & $-$0.061 [$-$0.090, $-$0.029] & $<$0.001 \\
 & Underexplored & 0.231 [0.208, 0.254] & $-$0.001 [$-$0.028, +0.025] & 0.932 & $-$0.084 [$-$0.108, $-$0.060] & $<$0.001 \\
\addlinespace
\multicolumn{7}{@{}l}{\emph{Dispersion}}\\
Humans & & 0.015 [0.013, 0.018] & & & & \\
Claude Code & End-to-end & 0.052 [0.046, 0.059] & +0.037 [+0.030, +0.044] & $<$0.001 &  &  \\
 & Self-choice & 0.048 [0.040, 0.059] & +0.033 [+0.024, +0.044] & $<$0.001 & $-$0.004 [$-$0.015, +0.008] & 0.491 \\
 & Deliberation & 0.043 [0.038, 0.049] & +0.028 [+0.022, +0.034] & $<$0.001 & $-$0.009 [$-$0.017, $-$0.001] & 0.065 \\
 & Random choice & 0.047 [0.038, 0.056] & +0.032 [+0.023, +0.041] & $<$0.001 & $-$0.006 [$-$0.016, +0.005] & 0.324 \\
 & Assigned team & 0.035 [0.029, 0.042] & +0.020 [+0.013, +0.028] & $<$0.001 & $-$0.017 [$-$0.026, $-$0.008] & 0.002 \\
 & Underexplored & 0.058 [0.041, 0.077] & +0.042 [+0.026, +0.063] & $<$0.001 & +0.005 [$-$0.012, +0.026] & 0.525 \\
Codex & End-to-end & 0.043 [0.038, 0.047] & +0.027 [+0.022, +0.033] & $<$0.001 &  &  \\
 & Self-choice & 0.029 [0.025, 0.033] & +0.014 [+0.009, +0.019] & $<$0.001 & $-$0.013 [$-$0.020, $-$0.007] & $<$0.001 \\
 & Deliberation & 0.036 [0.029, 0.043] & +0.021 [+0.014, +0.028] & $<$0.001 & $-$0.006 [$-$0.015, +0.002] & 0.151 \\
 & Random choice & 0.033 [0.028, 0.038] & +0.017 [+0.012, +0.024] & $<$0.001 & $-$0.010 [$-$0.017, $-$0.003] & 0.018 \\
 & Assigned team & 0.030 [0.024, 0.036] & +0.014 [+0.008, +0.021] & $<$0.001 & $-$0.013 [$-$0.021, $-$0.005] & 0.004 \\
 & Underexplored & 0.028 [0.022, 0.035] & +0.013 [+0.006, +0.020] & 0.001 & $-$0.015 [$-$0.022, $-$0.006] & 0.002 \\
\addlinespace
\multicolumn{7}{@{}l}{\emph{Entropy}}\\
Humans & & 0.028 [0.023, 0.035] & & & & \\
Claude Code & End-to-end & 0.118 [0.104, 0.133] & +0.090 [+0.075, +0.106] & $<$0.001 &  &  \\
 & Self-choice & 0.113 [0.096, 0.134] & +0.084 [+0.066, +0.106] & $<$0.001 & $-$0.005 [$-$0.028, +0.020] & 0.688 \\
 & Deliberation & 0.105 [0.096, 0.116] & +0.077 [+0.065, +0.089] & $<$0.001 & $-$0.013 [$-$0.031, +0.005] & 0.247 \\
 & Random choice & 0.111 [0.092, 0.130] & +0.083 [+0.063, +0.102] & $<$0.001 & $-$0.007 [$-$0.031, +0.017] & 0.579 \\
 & Assigned team & 0.084 [0.070, 0.099] & +0.056 [+0.040, +0.072] & $<$0.001 & $-$0.034 [$-$0.054, $-$0.013] & 0.007 \\
 & Underexplored & 0.131 [0.099, 0.168] & +0.103 [+0.070, +0.139] & $<$0.001 & +0.013 [$-$0.022, +0.054] & 0.452 \\
Codex & End-to-end & 0.089 [0.078, 0.100] & +0.061 [+0.048, +0.073] & $<$0.001 &  &  \\
 & Self-choice & 0.058 [0.046, 0.069] & +0.030 [+0.016, +0.042] & $<$0.001 & $-$0.031 [$-$0.047, $-$0.016] & 0.002 \\
 & Deliberation & 0.076 [0.061, 0.092] & +0.048 [+0.031, +0.064] & $<$0.001 & $-$0.013 [$-$0.032, +0.006] & 0.198 \\
 & Random choice & 0.070 [0.060, 0.081] & +0.041 [+0.029, +0.054] & $<$0.001 & $-$0.020 [$-$0.035, $-$0.004] & 0.034 \\
 & Assigned team & 0.059 [0.047, 0.072] & +0.030 [+0.017, +0.044] & $<$0.001 & $-$0.031 [$-$0.047, $-$0.014] & 0.002 \\
 & Underexplored & 0.050 [0.040, 0.060] & +0.021 [+0.010, +0.033] & 0.002 & $-$0.040 [$-$0.054, $-$0.025] & $<$0.001 \\
\midrule
\multicolumn{7}{@{}l}{\textbf{Panel B: collective level (cohort of 15)}}\\
\addlinespace[2pt]
\multicolumn{7}{@{}l}{\emph{Coverage}}\\
Humans & & 0.544 [0.484, 0.597] & & & & \\
Claude Code & End-to-end & 0.519 & $-$0.025 & 0.284 &  &  \\
 & Self-choice & 0.421 & $-$0.123 & $<$0.001 & $-$0.097 & $<$0.001 \\
 & Deliberation & 0.415 & $-$0.129 & $<$0.001 & $-$0.104 & $<$0.001 \\
 & Random choice & 0.541 & $-$0.003 & 0.928 & +0.022 & 0.527 \\
 & Assigned team & 0.553 & +0.009 & 0.780 & +0.035 & 0.301 \\
 & Underexplored & 0.497 & $-$0.047 & 0.177 & $-$0.022 & 0.527 \\
Codex & End-to-end & 0.435 & $-$0.109 & $<$0.001 &  &  \\
 & Self-choice & 0.421 & $-$0.123 & $<$0.001 & $-$0.013 & 0.813 \\
 & Deliberation & 0.453 & $-$0.091 & 0.004 & +0.018 & 0.722 \\
 & Random choice & 0.453 & $-$0.091 & 0.003 & +0.018 & 0.662 \\
 & Assigned team & 0.535 & $-$0.009 & 0.803 & +0.100 & 0.005 \\
 & Underexplored & 0.484 & $-$0.060 & 0.067 & +0.049 & 0.178 \\
\addlinespace
\multicolumn{7}{@{}l}{\emph{Dispersion}}\\
Humans & & 0.154 [0.131, 0.175] & & & & \\
Claude Code & End-to-end & 0.080 & $-$0.074 [$-$0.088, $-$0.060] & $<$0.001 &  &  \\
 & Self-choice & 0.084 & $-$0.070 [$-$0.096, $-$0.045] & $<$0.001 & +0.004 [$-$0.022, +0.028] & 0.765 \\
 & Deliberation & 0.065 & $-$0.089 [$-$0.111, $-$0.067] & $<$0.001 & $-$0.015 [$-$0.036, +0.006] & 0.091 \\
 & Random choice & 0.137 & $-$0.017 [$-$0.044, +0.014] & 0.239 & +0.057 [+0.030, +0.087] & $<$0.001 \\
 & Assigned team & 0.141 & $-$0.012 [$-$0.040, +0.019] & 0.374 & +0.061 [+0.035, +0.092] & $<$0.001 \\
 & Underexplored & 0.121 & $-$0.032 [$-$0.058, $-$0.009] & 0.019 & +0.042 [+0.017, +0.064] & 0.002 \\
Codex & End-to-end & 0.062 & $-$0.092 [$-$0.106, $-$0.078] & $<$0.001 &  &  \\
 & Self-choice & 0.106 & $-$0.048 [$-$0.068, $-$0.027] & $<$0.001 & +0.044 [+0.025, +0.063] & $<$0.001 \\
 & Deliberation & 0.114 & $-$0.040 [$-$0.070, $-$0.007] & 0.004 & +0.052 [+0.023, +0.085] & $<$0.001 \\
 & Random choice & 0.117 & $-$0.037 [$-$0.067, $-$0.006] & 0.008 & +0.055 [+0.027, +0.086] & $<$0.001 \\
 & Assigned team & 0.137 & $-$0.016 [$-$0.045, +0.011] & 0.252 & +0.076 [+0.047, +0.103] & $<$0.001 \\
 & Underexplored & 0.129 & $-$0.024 [$-$0.042, $-$0.005] & 0.071 & +0.068 [+0.051, +0.086] & $<$0.001 \\
\addlinespace
\multicolumn{7}{@{}l}{\emph{Entropy}}\\
Humans & & 0.334 [0.288, 0.376] & & & & \\
Claude Code & End-to-end & 0.230 & $-$0.105 [$-$0.136, $-$0.072] & $<$0.001 &  &  \\
 & Self-choice & 0.232 & $-$0.101 [$-$0.156, $-$0.059] & $<$0.001 & +0.003 [$-$0.051, +0.042] & 0.901 \\
 & Deliberation & 0.199 & $-$0.135 [$-$0.181, $-$0.094] & $<$0.001 & $-$0.030 [$-$0.074, +0.006] & 0.150 \\
 & Random choice & 0.330 & $-$0.004 [$-$0.069, +0.035] & 0.891 & +0.101 [+0.039, +0.136] & $<$0.001 \\
 & Assigned team & 0.330 & $-$0.004 [$-$0.074, +0.037] & 0.902 & +0.100 [+0.032, +0.136] & $<$0.001 \\
 & Underexplored & 0.305 & $-$0.029 [$-$0.091, +0.012] & 0.361 & +0.076 [+0.014, +0.111] & 0.015 \\
Codex & End-to-end & 0.182 & $-$0.153 [$-$0.180, $-$0.120] & $<$0.001 &  &  \\
 & Self-choice & 0.241 & $-$0.093 [$-$0.141, $-$0.064] & 0.001 & +0.059 [+0.014, +0.079] & 0.011 \\
 & Deliberation & 0.273 & $-$0.060 [$-$0.129, $-$0.017] & 0.049 & +0.092 [+0.026, +0.129] & 0.001 \\
 & Random choice & 0.277 & $-$0.056 [$-$0.121, $-$0.016] & 0.058 & +0.096 [+0.034, +0.129] & 0.001 \\
 & Assigned team & 0.308 & $-$0.026 [$-$0.099, +0.013] & 0.403 & +0.126 [+0.055, +0.157] & $<$0.001 \\
 & Underexplored & 0.288 & $-$0.045 [$-$0.099, $-$0.021] & 0.109 & +0.107 [+0.057, +0.124] & 0.002 \\
\end{longtable}
\endgroup

\clearpage

\subsubsection{Robustness of Claude Code Results}
\label{si:choice_robustness}

This section documents the analysis behind Fig.~\ref{fig:choice_heterogeneity}, which asks whether the interventions that change how agents choose among methods also change how much their effect estimates vary. We describe the estimator and the matched-cohort tests, report how much power the comparison has at 15 analysts, give the results for every condition, and show how sensitive they are to the construction of the effects and to individual runs.

\begin{figure}[h]
\centering
\includegraphics[width=0.8\textwidth]{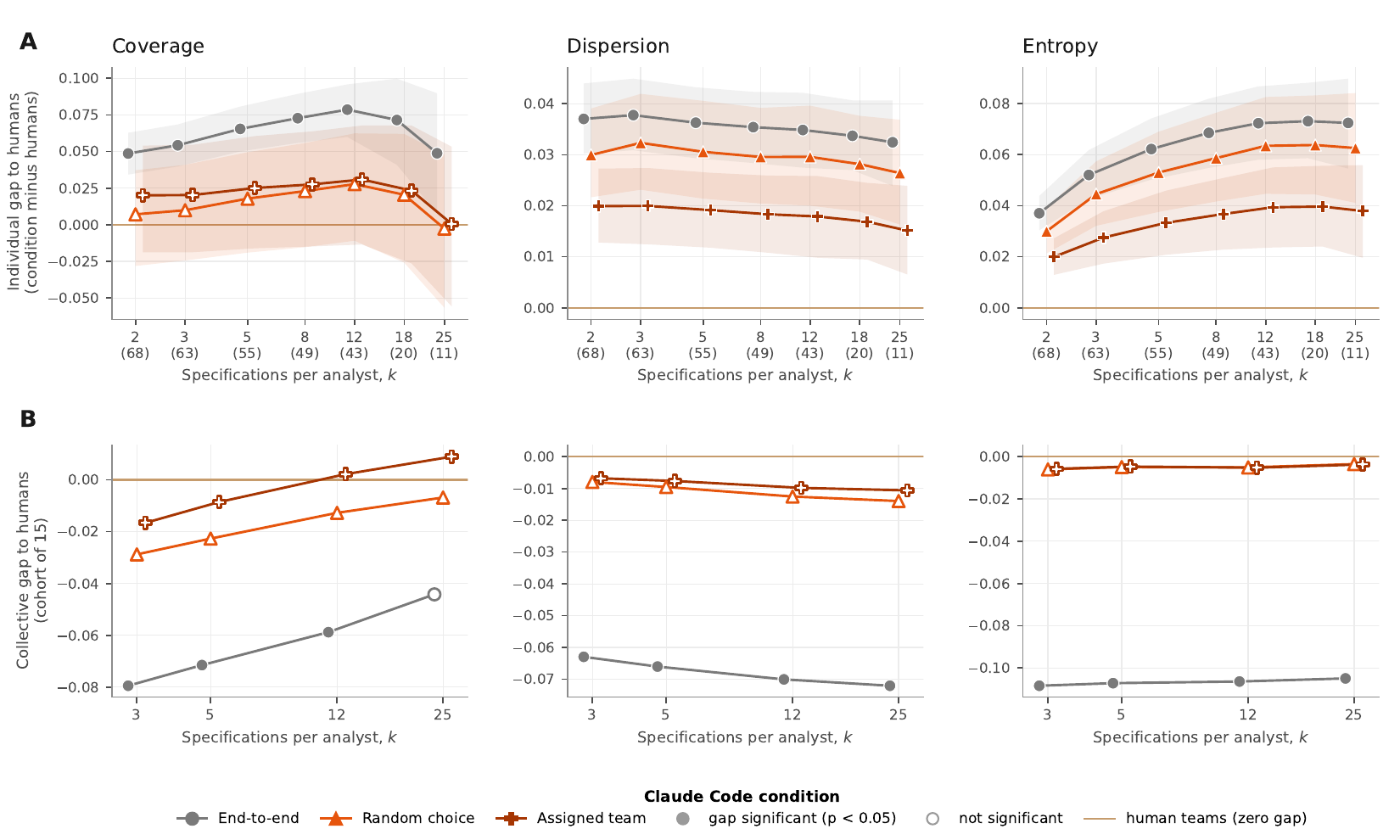}
\caption{\textbf{Claude Code's gap to human teams at a matched number of specifications.}
Each panel shows the difference between a Claude Code condition and human teams (condition minus humans) as a function of the specification budget $k$, for coverage, dispersion, and entropy. \textbf{(A)} Individual level: analysts reporting at least $k$ specifications are reduced to $k$ randomly sampled specifications, following Alizadeh et al.~\citeyearpar{alizadeh2026homogenize} (coverage by exact rarefaction; dispersion and entropy averaged over 200 draws). The number of eligible human teams is shown in parentheses below each budget; all agent runs report at least 19 specifications. Bands are 95\% bootstrap intervals over analysts (10{,}000 resamples). At $k=2$, dispersion and entropy coincide by construction. \textbf{(B)} Collective level: each analyst is capped at $\min(n_i,k)$ specifications, retaining all 69 human teams, and measures for cohorts of 15 analysts are averaged over random draws of analysts and specifications. Filled markers indicate a significant gap from humans by two-sided permutation test (10{,}000 draws, $p<0.05$); hollow markers indicate no significant gap. Under random and assigned-team choice, collective diversity shows no detectable gap to the human benchmark across specification budgets, while individual dispersion and entropy remain higher than for human teams; the individual coverage advantage disappears once specification counts are matched.}
\label{fig:si_choice_matched_specs}
\end{figure}

\inputpreprinttable{\begin{table}[ht]
\centering
\footnotesize
\setlength{\tabcolsep}{4pt}
\caption{\textbf{Matched number of reported specifications (Claude Code), at $k=12$.} $k=12$ is the median number of specifications reported by a human team. Individual level: each analyst reporting at least 12 specifications is reduced to 12 randomly drawn specifications (coverage by exact rarefaction; dispersion and entropy averaged over 200 draws), leaving 43 human teams and all agent runs. Collective level: every analyst is capped at 12 specifications, so all 69 human teams remain, and cohort measures for 15 analysts are averaged over random draws of analysts and specifications. $\Delta$: condition minus human teams, with a 95\% bootstrap interval over analysts at the individual level; $p$: two-sided permutation test over analyst labels (10{,}000 draws). Other budgets are shown in Fig.~\ref{fig:si_choice_matched_specs}.}
\label{tab:si_choice_matched_k12}
\begin{tabular}{@{}l l l l l l l l@{}}
\toprule
 & & \multicolumn{3}{c}{Individual (43 human teams)} & \multicolumn{3}{c}{Collective (69 human teams)} \\
\cmidrule(lr){3-5}\cmidrule(l){6-8}
Metric & Condition & Humans & $\Delta$ [95\% CI] & $p$ & Humans & $\Delta$ & $p$ \\
\midrule
Coverage & End-to-end & 0.242 & +0.079 [+0.060, +0.096] & $<$0.001 & 0.545 & $-$0.059 & 0.035 \\
 & Random choice &  & +0.028 [$-$0.011, +0.062] & 0.120 &  & $-$0.013 & 0.714 \\
 & Assigned team &  & +0.031 [$-$0.013, +0.068] & 0.093 &  & +0.002 & 0.953 \\
\addlinespace
Dispersion & End-to-end & 0.017 & +0.035 [+0.027, +0.042] & $<$0.001 & 0.155 & $-$0.070 & $<$0.001 \\
 & Random choice &  & +0.030 [+0.020, +0.040] & $<$0.001 &  & $-$0.013 & 0.417 \\
 & Assigned team &  & +0.018 [+0.010, +0.026] & $<$0.001 &  & $-$0.010 & 0.520 \\
\addlinespace
Entropy & End-to-end & 0.034 & +0.072 [+0.058, +0.087] & $<$0.001 & 0.335 & $-$0.106 & $<$0.001 \\
 & Random choice &  & +0.063 [+0.045, +0.083] & $<$0.001 &  & $-$0.005 & 0.869 \\
 & Assigned team &  & +0.039 [+0.024, +0.055] & $<$0.001 &  & $-$0.005 & 0.861 \\
\bottomrule
\end{tabular}
\end{table}
}

\inputpreprinttable{\begin{table}[ht]
\centering
\footnotesize
\setlength{\tabcolsep}{4pt}
\caption{\textbf{Sensitivity to the coding of human method decisions (Claude Code).} Human teams are coded with the original CRI hand coding instead of the automated annotator; agent runs keep the automated coding. Individual level: per-analyst measure averaged over analysts; collective level: cohort of 15 analysts. $\Delta$: condition minus human teams, with a 95\% bootstrap interval over analysts (none for collective coverage); $p$: two-sided permutation test over analyst labels. The last two columns repeat the main-analysis contrast against automatically coded humans (Table~\ref{tab:si_choice_two_level}). 69 human teams; 30 end-to-end runs and 15 runs per intervention. All bootstraps and permutations use 10{,}000 draws.}
\label{tab:si_choice_handcoded}
\begin{tabular}{@{}l l l l l l l l@{}}
\toprule
 & & & \multicolumn{3}{c}{Hand-coded humans} & \multicolumn{2}{c}{Automatically coded humans} \\
\cmidrule(lr){4-6}\cmidrule(l){7-8}
Level & Metric & Condition & Humans & $\Delta$ [95\% CI] & $p$ & $\Delta$ & $p$ \\
\midrule
Individual & Coverage & End-to-end & 0.277 & +0.070 [+0.051, +0.089] & $<$0.001 & +0.114 & $<$0.001 \\
 &  & Random choice &  & +0.022 [$-$0.016, +0.058] & 0.178 & +0.067 & $<$0.001 \\
 &  & Assigned team &  & +0.023 [$-$0.018, +0.062] & 0.169 & +0.068 & $<$0.001 \\
\addlinespace
 & Dispersion & End-to-end & 0.027 & +0.025 [+0.018, +0.033] & $<$0.001 & +0.037 & $<$0.001 \\
 &  & Random choice &  & +0.020 [+0.010, +0.030] & 0.002 & +0.032 & $<$0.001 \\
 &  & Assigned team &  & +0.009 [+0.000, +0.017] & 0.117 & +0.020 & $<$0.001 \\
\addlinespace
 & Entropy & End-to-end & 0.050 & +0.068 [+0.051, +0.085] & $<$0.001 & +0.090 & $<$0.001 \\
 &  & Random choice &  & +0.061 [+0.040, +0.082] & $<$0.001 & +0.083 & $<$0.001 \\
 &  & Assigned team &  & +0.034 [+0.017, +0.052] & 0.005 & +0.056 & $<$0.001 \\
\midrule
Collective & Coverage & End-to-end & 0.634 & $-$0.115 & $<$0.001 & $-$0.025 & 0.284 \\
 &  & Random choice &  & $-$0.093 & 0.013 & $-$0.003 & 0.928 \\
 &  & Assigned team &  & $-$0.081 & 0.035 & +0.009 & 0.780 \\
\addlinespace
 & Dispersion & End-to-end & 0.169 & $-$0.089 [$-$0.105, $-$0.073] & $<$0.001 & $-$0.074 & $<$0.001 \\
 &  & Random choice &  & $-$0.032 [$-$0.060, $-$0.001] & 0.060 & $-$0.017 & 0.239 \\
 &  & Assigned team &  & $-$0.028 [$-$0.056, +0.005] & 0.106 & $-$0.012 & 0.374 \\
\addlinespace
 & Entropy & End-to-end & 0.376 & $-$0.145 [$-$0.181, $-$0.108] & $<$0.001 & $-$0.105 & $<$0.001 \\
 &  & Random choice &  & $-$0.045 [$-$0.113, $-$0.003] & 0.198 & $-$0.004 & 0.891 \\
 &  & Assigned team &  & $-$0.045 [$-$0.117, $-$0.004] & 0.203 & $-$0.004 & 0.902 \\
\bottomrule
\end{tabular}
\end{table}
}

\clearpage
\clearpage

\subsubsection{Analytical heterogeneity under the choice conditions}
\label{si:choice_heterogeneity}

\paragraph{Estimator.}
Following Holzmeister et al.~\citeyearpar{holzmeister2024heterogeneity} and Alizadeh et al.~\citeyearpar{alizadeh2026homogenize}, we fit a three-level random-effects model with effects nested in analysts, estimated by REML. We report heterogeneity between analysts ($\tau_{\mathrm{between}}$) and across specifications within analysts ($\tau_{\mathrm{within}}$). Effects are average marginal effects on the outcome's natural scale, with the Breznau et al.~\citeyearpar{breznau2022observing} stock--flow adjustment computed separately within each population. Humans are represented by team-tests and agents by runs; unusable agent effects are excluded as in Alizadeh et al.~\citeyearpar{alizadeh2026homogenize}. The human sample contains 84 team-tests from 69 teams after exclusions.

\paragraph{Matched cohort size.}
All comparisons use cohorts of 15 analysts. Each intervention is fitted on its 15 runs; human and end-to-end reference values are averaged over 10{,}000 random 15-analyst cohorts. Contrasts are condition minus reference. Intervals use run-level cluster bootstrap resampling, and significance is assessed by permutation tests over analyst labels. Because matched human cohorts are variable at this size, we report contrasts with both human and end-to-end cohorts.

\paragraph{Results.}
For Claude Code, no intervention differs significantly from human cohorts on either heterogeneity component ($p\geq0.079$). Deliberation and assigned-team choice reduce within-run heterogeneity relative to end-to-end ($p=0.014$ and $0.016$), while random and underexplored choice remain near the end-to-end level. Self-choice has the largest point estimates but is highly sensitive to a single run.

For Codex, self-choice and underexplored choice increase within-run heterogeneity relative to both human cohorts and end-to-end runs; deliberation and random choice also increase point estimates, but with wider uncertainty. Between-run effects are weaker: only random choice exceeds the end-to-end level. Assigned-team choice remains comparable to both human and end-to-end cohorts on both components. Full estimates and tests are reported in Table~\ref{tab:si_choice_heterogeneity}.

\begin{figure}[ht]
\centering
\includegraphics[width=\textwidth]{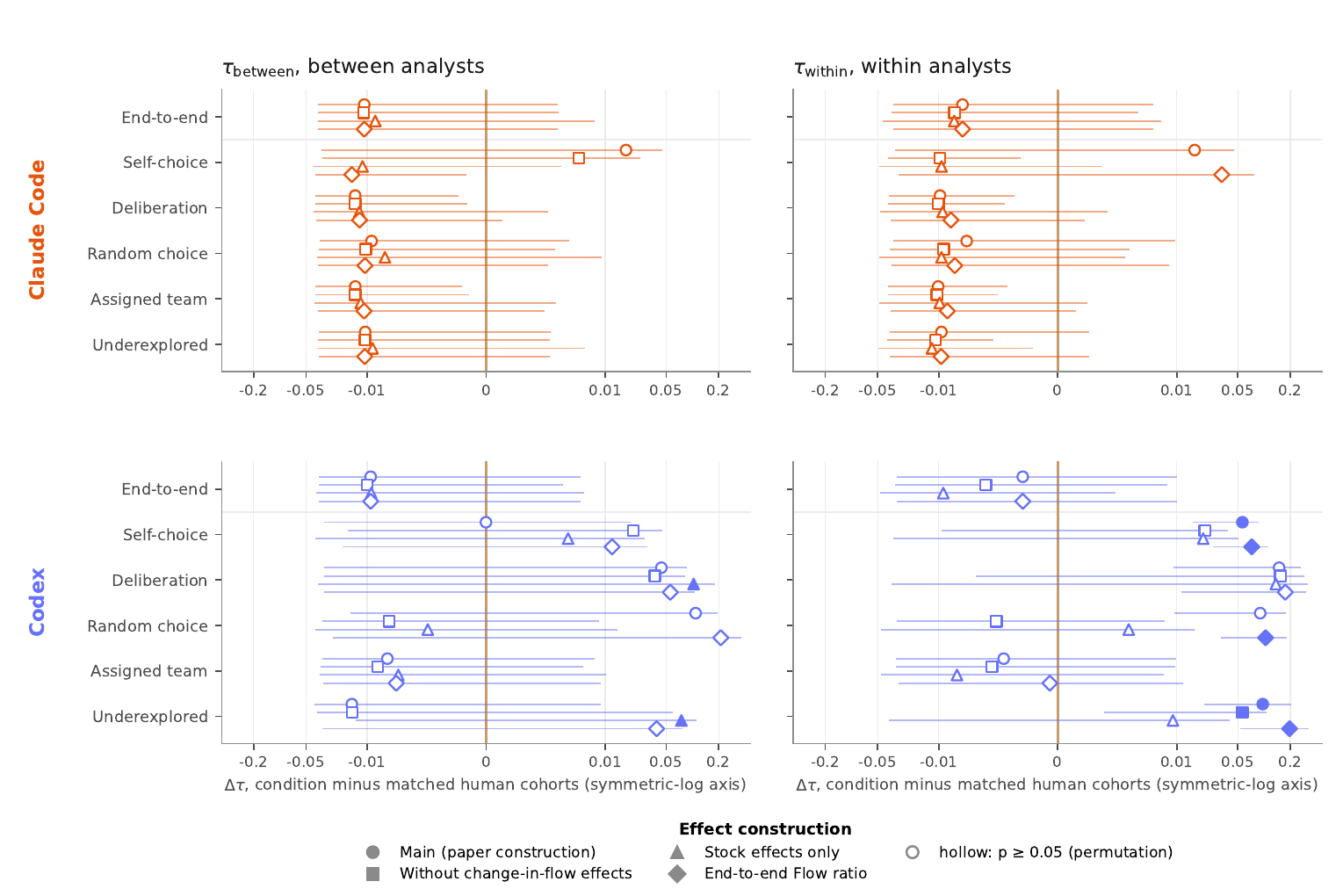}
\caption{\textbf{Sensitivity of analytical heterogeneity to effect construction.}
Markers show each condition's gap in $\tau$ relative to matched cohorts of 15 human team-tests, between analysts (left) and within analysts (right), under four effect constructions: the main construction, excluding change-in-flow effects, stock effects only, and rescaling each condition by its agent's end-to-end stock--flow ratio. Bars are 95\% bootstrap intervals; filled markers indicate $p<0.05$ by permutation test. Claude Code's gaps remain non-significant across constructions. Codex's largest within-run increases are sensitive to effect construction, with the most robust increase under underexplored choice.}
\label{fig:si_choice_heterogeneity_sens}
\end{figure}

\paragraph{Sensitivity to effect construction.}
Because change-in-flow measures have substantially larger coefficients than stock and flow measures, and become more common under several Codex interventions, we repeat the analysis under three alternatives: excluding change-in-flow effects, using stock effects only, and rescaling all conditions with the agent-specific end-to-end stock--flow ratio (Table~\ref{tab:si_choice_heterogeneity_sens}; Fig.~\ref{fig:si_choice_heterogeneity_sens}). Claude Code's conclusions are unchanged. For Codex, the self-choice and random-choice increases weaken substantially when change-in-flow effects are removed, whereas the underexplored increase is more robust across constructions. With stock effects only, within-run differences disappear, although some between-run differences remain. Thus, part of Codex's heterogeneity increase reflects the use of differently scaled outcome constructions rather than broader variation within a common effect scale.

\paragraph{Single-run influence.}
Leave-one-run-out analyses show that several large point estimates are driven by individual runs. Claude Code's self-choice between-run estimate falls from 0.032 to 0.0006 when one influential run is removed. Codex's random-choice between-run estimate also varies substantially across leave-one-out fits, whereas the elevated within-run heterogeneity under deliberation and underexplored choice is more stable. See Table~\ref{tab:si_choice_heterogeneity}.

  \begingroup
  \renewcommand{\cite}[1]{\citeyearpar{alizadeh2026homogenize}}%
  \inputpreprintlongtable{\begin{scriptsize}
\setlength{\tabcolsep}{2pt}
\begin{longtable}{@{}l l l l l l l l@{}}
\caption{\textbf{Analytical heterogeneity under the choice conditions, matched to cohorts of 15 analysts.} Values and tests corresponding to Fig.~\ref{fig:choice_heterogeneity}. $\tau$ is the standard deviation of true effects from a three-level random-effects model (REML), measured between analysts ($\tau_{\mathrm{between}}$) and across specifications within analysts ($\tau_{\mathrm{within}}$), on the outcome scale of Alizadeh et al.~\cite{alizadeh2026ai}. Human team-tests ($n=84$) and end-to-end runs ($n=30$ per agent) are evaluated over 10{,}000 random 15-analyst cohorts; brackets give their central 95\% range. Intervention estimates use all 15 runs with 95\% cluster-bootstrap intervals; LOO gives the leave-one-run-out range. $\Delta$ is the condition minus the matched reference, with 95\% bootstrap intervals. $p_{\mathrm{boot}}$ and $p_{\mathrm{perm}}$ are two-sided bootstrap and permutation tests, respectively. All resampling uses 10{,}000 draws. E2E denotes end-to-end.}\label{tab:si_choice_heterogeneity}\\
\toprule
Agent & Condition & $\tau$ [95\% CI] & LOO range & $\Delta$ vs.\ humans [95\% CI] & $p_{\mathrm{boot}}$ & $p_{\mathrm{perm}}$ & $\Delta$ vs.\ E2E ($p_{\mathrm{perm}}$) \\
\midrule
\endfirsthead
\multicolumn{8}{@{}l}{\emph{Table~\ref{tab:si_choice_heterogeneity} continued}}\\
\toprule
Agent & Condition & $\tau$ [95\% CI] & LOO range & $\Delta$ vs.\ humans [95\% CI] & $p_{\mathrm{boot}}$ & $p_{\mathrm{perm}}$ & $\Delta$ vs.\ E2E ($p_{\mathrm{perm}}$) \\
\midrule
\endhead
\bottomrule
\endlastfoot
\multicolumn{8}{@{}l}{\textbf{Panel A: $\tau_{\mathrm{between}}$, between analysts}}\\
Humans & Team-test cohorts & 0.0149 [0.0028, 0.0367] & & & & & \\
\addlinespace[2pt]
Claude Code & End-to-end cohorts & 0.0042 [0.0017, 0.0063] & & $-$0.0108 [$-$0.0359, +0.0028] & 0.168 & 0.116 & \\
 & Self-choice & 0.0322 [0.0004, 0.0518] & 0.0006--0.0335 & +0.0173 [$-$0.0324, +0.0436] & 0.753 & 0.240 & +0.0281 (0.198) \\
 & Deliberation & 0.0012 [0.0006, 0.0017] & 0.0009--0.0013 & $-$0.0137 [$-$0.0385, $-$0.0010] & 0.033 & 0.079 & $-$0.0029 (0.468) \\
 & Random choice & 0.0061 [0.0030, 0.0078] & 0.0044--0.0063 & $-$0.0089 [$-$0.0343, +0.0038] & 0.266 & 0.289 & +0.0019 (0.575) \\
 & Assigned team & 0.0013 [0.0008, 0.0017] & 0.0011--0.0014 & $-$0.0136 [$-$0.0384, $-$0.0009] & 0.036 & 0.106 & $-$0.0029 (0.468) \\
 & Underexplored & 0.0044 [0.0024, 0.0057] & 0.0038--0.0046 & $-$0.0105 [$-$0.0352, +0.0023] & 0.159 & 0.165 & +0.0003 (0.955) \\
\addlinespace[2pt]
Codex & End-to-end cohorts & 0.0059 [0.0018, 0.0088] & & $-$0.0091 [$-$0.0348, +0.0052] & 0.305 & 0.303 & \\
 & Self-choice & 0.0149 [0.0000, 0.0281] & 0.0096--0.0175 & $-$0.0000 [$-$0.0306, +0.0193] & 0.989 & 1.000 & +0.0091 (0.378) \\
 & Deliberation & 0.0590 [0.0000, 0.0949] & 0.0000--0.0635 & +0.0440 [$-$0.0308, +0.0847] & 0.628 & 0.140 & +0.0531 (0.263) \\
 & Random choice & 0.1235 [0.0058, 0.1985] & 0.0254--0.1283 & +0.1086 [$-$0.0151, +0.1885] & 0.220 & 0.085 & +0.1177 (0.042) \\
 & Assigned team & 0.0091 [0.0017, 0.0125] & 0.0074--0.0095 & $-$0.0058 [$-$0.0320, +0.0074] & 0.583 & 0.555 & +0.0032 (0.422) \\
 & Underexplored & 0.0000 [0.0000, 0.0201] & 0.0000--0.0000 & $-$0.0149 [$-$0.0389, +0.0087] & 0.133 & 0.286 & $-$0.0059 (0.685) \\
\midrule
\multicolumn{8}{@{}l}{\textbf{Panel B: $\tau_{\mathrm{within}}$, within analysts}}\\
Humans & Team-test cohorts & 0.0114 [0.0037, 0.0363] & & & & & \\
\addlinespace[2pt]
Claude Code & End-to-end cohorts & 0.0060 [0.0040, 0.0094] & & $-$0.0053 [$-$0.0325, +0.0052] & 0.603 & 0.235 & \\
 & Self-choice & 0.0273 [0.0005, 0.0510] & 0.0006--0.0295 & +0.0160 [$-$0.0313, +0.0438] & 0.779 & 0.375 & +0.0213 (0.386) \\
 & Deliberation & 0.0017 [0.0013, 0.0024] & 0.0016--0.0019 & $-$0.0097 [$-$0.0367, $-$0.0015] & 0.018 & 0.086 & $-$0.0043 (0.014) \\
 & Random choice & 0.0066 [0.0014, 0.0156] & 0.0037--0.0094 & $-$0.0048 [$-$0.0323, +0.0093] & 0.760 & 0.510 & +0.0006 (0.869) \\
 & Assigned team & 0.0012 [0.0004, 0.0026] & 0.0009--0.0015 & $-$0.0101 [$-$0.0373, $-$0.0018] & 0.018 & 0.107 & $-$0.0048 (0.016) \\
 & Underexplored & 0.0021 [0.0003, 0.0066] & 0.0007--0.0035 & $-$0.0093 [$-$0.0359, +0.0010] & 0.106 & 0.100 & $-$0.0040 (0.109) \\
\addlinespace[2pt]
Codex & End-to-end cohorts & 0.0102 [0.0047, 0.0139] & & $-$0.0012 [$-$0.0296, +0.0099] & 0.795 & 0.854 & \\
 & Self-choice & 0.0678 [0.0334, 0.0945] & 0.0609--0.0744 & +0.0564 [+0.0155, +0.0857] & 0.011 & 0.010 & +0.0576 (0.002) \\
 & Deliberation & 0.1601 [0.0211, 0.2646] & 0.1113--0.1751 & +0.1487 [+0.0093, +0.2555] & 0.026 & 0.066 & +0.1499 (0.107) \\
 & Random choice & 0.1017 [0.0236, 0.1830] & 0.0495--0.1129 & +0.0903 [+0.0095, +0.1729] & 0.025 & 0.116 & +0.0915 (0.088) \\
 & Assigned team & 0.0095 [0.0037, 0.0157] & 0.0055--0.0105 & $-$0.0019 [$-$0.0300, +0.0095] & 0.926 & 0.803 & $-$0.0007 (0.890) \\
 & Underexplored & 0.1079 [0.0359, 0.2116] & 0.0747--0.1436 & +0.0965 [+0.0212, +0.2015] & 0.007 & 0.002 & +0.0977 ($<$0.001) \\
\end{longtable}
\end{scriptsize}
}%
  \endgroup

\inputpreprinttable{\begin{table}[ht]
\centering
\footnotesize
\setlength{\tabcolsep}{3.5pt}
\caption{\textbf{Sensitivity of the heterogeneity contrasts to the effect construction.} Each cell gives $\Delta\tau$, the condition minus matched human cohorts, and its permutation $p$ in parentheses. \emph{Main}: the paper's construction, with Breznau et al.'s Flow ratio computed within each population. \emph{No change in flow}: change-in-flow effects removed in every population; their coefficients are on a scale up to an order of magnitude larger than stock and flow effects. \emph{Stock only}: only stock effects, so no Flow rescaling is involved; conditions then keep fewer than 15 runs in some cells, and reference cohorts are matched to that size. \emph{End-to-end Flow ratio}: every condition uses its agent's end-to-end Flow ratio instead of its own. Same estimators and draws as Table~\ref{tab:si_choice_heterogeneity}.}
\label{tab:si_choice_heterogeneity_sens}
\begin{tabular}{@{}l l l l l l@{}}
\toprule
Agent & Condition & Main & No change in flow & Stock only & End-to-end Flow ratio \\
\midrule
\multicolumn{6}{@{}l}{\textbf{$\tau_{\mathrm{between}}$}}\\
Claude Code & End-to-end & $-$0.0108 (0.116) & $-$0.0109 (0.111) & $-$0.0081 (0.348) & $-$0.0108 (0.116) \\
 & Self-choice & +0.0173 (0.240) & +0.0050 (0.673) & $-$0.0113 (0.321)$^{n=14}$ & $-$0.0149 (0.114) \\
 & Deliberation & $-$0.0137 (0.079) & $-$0.0137 (0.084) & $-$0.0123 (0.262) & $-$0.0122 (0.106) \\
 & Random choice & $-$0.0089 (0.289) & $-$0.0104 (0.227) & $-$0.0062 (0.541)$^{n=14}$ & $-$0.0106 (0.212) \\
 & Assigned team & $-$0.0136 (0.106) & $-$0.0137 (0.110) & $-$0.0118 (0.299) & $-$0.0108 (0.192) \\
 & Underexplored & $-$0.0105 (0.165) & $-$0.0106 (0.168) & $-$0.0086 (0.358) & $-$0.0106 (0.160) \\
\addlinespace[2pt]
Codex & End-to-end & $-$0.0091 (0.303) & $-$0.0100 (0.254) & $-$0.0090 (0.404) & $-$0.0091 (0.303) \\
 & Self-choice & $-$0.0000 (1.000) & +0.0209 (0.108) & +0.0037 (0.797)$^{n=10}$ & +0.0120 (0.329) \\
 & Deliberation & +0.0440 (0.140) & +0.0369 (0.151) & +0.1030 (0.042)$^{n=11}$ & +0.0557 (0.136) \\
 & Random choice & +0.1086 (0.085) & $-$0.0056 (0.584) & $-$0.0020 (0.862)$^{n=10}$ & +0.2116 (0.139) \\
 & Assigned team & $-$0.0058 (0.555) & $-$0.0075 (0.460) & $-$0.0044 (0.703)$^{n=14}$ & $-$0.0046 (0.640) \\
 & Underexplored & $-$0.0149 (0.286) & $-$0.0148 (0.400) & +0.0746 (0.001)$^{n=11}$ & +0.0388 (0.068) \\
\midrule
\multicolumn{6}{@{}l}{\textbf{$\tau_{\mathrm{within}}$}}\\
Claude Code & End-to-end & $-$0.0053 (0.235) & $-$0.0066 (0.153) & $-$0.0066 (0.377) & $-$0.0053 (0.235) \\
 & Self-choice & +0.0160 (0.375) & $-$0.0097 (0.121) & $-$0.0093 (0.328)$^{n=14}$ & +0.0327 (0.271) \\
 & Deliberation & $-$0.0097 (0.086) & $-$0.0101 (0.087) & $-$0.0090 (0.306) & $-$0.0072 (0.129) \\
 & Random choice & $-$0.0048 (0.510) & $-$0.0088 (0.171) & $-$0.0093 (0.305)$^{n=14}$ & $-$0.0065 (0.364) \\
 & Assigned team & $-$0.0101 (0.107) & $-$0.0105 (0.107) & $-$0.0097 (0.313) & $-$0.0080 (0.155) \\
 & Underexplored & $-$0.0093 (0.100) & $-$0.0108 (0.084) & $-$0.0119 (0.194) & $-$0.0094 (0.098) \\
\addlinespace[2pt]
Codex & End-to-end & $-$0.0012 (0.854) & $-$0.0029 (0.660) & $-$0.0089 (0.477) & $-$0.0012 (0.854) \\
 & Self-choice & +0.0564 (0.010) & +0.0209 (0.074) & +0.0200 (0.251)$^{n=10}$ & +0.0722 (0.006) \\
 & Deliberation & +0.1487 (0.066) & +0.1534 (0.070) & +0.1366 (0.125)$^{n=11}$ & +0.1749 (0.064) \\
 & Random choice & +0.0903 (0.116) & $-$0.0022 (0.743) & +0.0028 (0.796)$^{n=10}$ & +0.1039 (0.037) \\
 & Assigned team & $-$0.0019 (0.803) & $-$0.0024 (0.745) & $-$0.0062 (0.621)$^{n=14}$ & $-$0.0003 (0.973) \\
 & Underexplored & +0.0965 (0.002) & +0.0563 (0.003) & +0.0090 (0.482)$^{n=11}$ & +0.1963 (0.001) \\
\bottomrule
\end{tabular}
\end{table}
}

\clearpage
\clearpage

\section{RQ2: Option generation and option selection}
\label{si:rq2}

This section documents the analyses behind Fig.~\ref{fig:generation_selection}: how checkpoint menus were recorded and coded, how the coding was validated, how human teams were mapped to the same categories, and the robustness analyses.

\paragraph{Checkpoint menus and coding.}
Across the five intervention conditions, each agent paused at four checkpoints and listed alternatives for sampling, measurement, model specification, and the conclusion rule. We recorded both the menu and the selected option. Under random choice, selections were made by a pre-committed uniform randomization script; all logged draws match the realized selections. We extracted 3{,}186 menu options and coded each concrete option on eleven attributes covering sampling, measurement, estimation, inference, and the conclusion rule. Options that did not determine an attribute were coded as unspecified. Coding was performed by Claude using only the option text, blind to agent, condition, and whether the option was selected.

\paragraph{Validation and human benchmark.}
Two research assistants independently recoded a stratified sample of 320 options, blind to the model codes and experimental condition. Agreement with the final automated coding was 95--100\% across all attributes ($\kappa\geq0.92$; Table~\ref{tab:si_rq2_validation}). For nine attributes, we mapped the 69 human teams' original CRI coding onto the same categories. Because the human coding is coarser than the menu coding, these mappings make matches easier and likely overstate how closely agent menus reproduce human practice.

\paragraph{Generation and selection.}
Table~\ref{tab:si_rq2_generation} compares the alternatives offered by one menu and by cohorts of 15 menus with those used by one and 15 human teams. Cohort values are expected numbers of distinct alternatives over random 15-unit cohorts. Table~\ref{tab:si_rq2_breadth} reports menu breadth by agent and condition.

To isolate selection, we compare the diversity of observed picks with the diversity expected if each run selected uniformly at random from its own menu. Holding the menu fixed separates selection from option generation. Diversity is measured using normalized entropy, with reference distributions from 10{,}000 simulated random selections (Table~\ref{tab:si_rq2_concentration}). Random-choice runs provide an empirical check and show no excess concentration relative to this reference.

\paragraph{Robustness of the selection results.}
We conduct three checks (Table~\ref{tab:si_rq2_robustness}). First, because earlier selections can affect later menus, we compare the later menus of self-choice and deliberation runs with those of random-choice runs. Random-choice menus become somewhat more diverse than self-choice menus, so part of the self-choice contrast may reflect downstream menu differences. Deliberation menus do not differ detectably from random-choice menus, and deliberation produces equal or greater diversity losses, supporting a selection-based interpretation.

Second, we distinguish shared preferences from first-position bias using a conditional logit model of option selection. Each option is characterized by whether it appears first and by its popularity across the agent's other runs in the same condition. Popularity strongly predicts selection, whereas first position has no detectable effect once popularity is controlled (Table~\ref{tab:si_rq2_choice_model}). A direct comparison of cases in which the first-listed and most popular options differ yields the same pattern (Table~\ref{tab:si_rq2_content_position}).

Third, we correct the eleven concentration tests per agent for multiple comparisons. Under self-choice, three attributes for Claude Code and five for Codex remain significant after Benjamini--Hochberg correction; under deliberation, six and three remain significant, respectively.

\paragraph{Locating Codex's residual gap.}
Although random selection removes the effect of Codex's own selection preferences, its realized analyses remain less diverse than human teams. To locate this residual gap, we partition the 159 methodological decisions into 33 determined by the selected menu option (\emph{menu-settled}) and 126 left for the agent to determine while implementing that option (\emph{agent-filled}; Table~\ref{tab:si_rq2_decision_split}). The partition was defined from the menu codebook before computing diversity.

Under random choice, Codex matches human cohorts on the menu-settled decisions but falls below them on the agent-filled decisions; Claude Code matches humans on both sets. Because Codex's narrowest menus concern control sets, we repeat the analysis after removing 46 control decisions. The gap on the remaining agent-filled decisions is essentially unchanged, indicating that Codex's residual homogenization arises primarily in methodological details determined outside the surfaced option set.

\paragraph{Realized analyses.}
Table~\ref{tab:si_rq2_selection} reports the generation limit (random choice minus human cohorts) and each selector's difference from random choice at both the individual and collective levels. Underexplored choice does not differ collectively from random choice for either agent ($p\geq0.29$), whereas assigned-team choice increases Codex's collective coverage ($+0.082$, $p=0.008$), consistent with assigned-team guidance reaching alternatives that uniform random selection rarely chooses.

\inputpreprinttable{\begin{table}[ht]
\centering
\footnotesize
\setlength{\tabcolsep}{4pt}
\caption{\textbf{Human validation of the menu codes.} Two research assistants independently coded a stratified random sample of 320 options (80 per checkpoint, half of them options that were selected), blind to agent, condition and selection, following written instructions and the binding coding conventions. Agreement is the share of options coded identically; $\kappa$ is Cohen's kappa. Model vs.\ consensus compares the final codes with the options on which both assistants agreed. The within/between split differs only by convention (the coder wrote ``no'' and the assistants ``unspecified'' when an option does not address the immigration measure); it is not used in the analysis.}
\label{tab:si_rq2_validation}
\begin{tabular}{@{}l l c c c c c@{}}
\toprule
 & & \multicolumn{2}{c}{Assistant 1 vs.\ 2} & & \multicolumn{2}{c}{Model vs.\ consensus} \\
\cmidrule(lr){3-4}\cmidrule(l){6-7}
Checkpoint & Attribute & Agreement & $\kappa$ & $n$ agreed & Agreement & $\kappa$ \\
\midrule
Sample & Countries & 0.95 & 0.93 & 76 & 1.00 & 1.00 \\
 & Waves & 1.00 & 1.00 & 80 & 0.99 & 0.98 \\
 & Panel rule & 0.96 & 0.93 & 77 & 0.99 & 0.98 \\
Measurement & Outcome form & 1.00 & 1.00 & 80 & 0.99 & 0.98 \\
 & Stock source & 1.00 & 1.00 & 80 & 0.95 & 0.94 \\
 & Flow measure & 0.95 & 0.92 & 76 & 0.95 & 0.92 \\
 & Within/between split & 1.00 & 1.00 & 80 & 0.71 & 0.07 \\
 & Lag & 1.00 & 1.00 & 80 & 1.00 & 1.00 \\
 & Controls & 0.99 & 0.97 & 79 & 1.00 & 1.00 \\
Model & Estimator & 1.00 & 1.00 & 80 & 0.99 & 0.98 \\
 & Inference & 1.00 & 1.00 & 80 & 1.00 & 1.00 \\
Decision rule & Decision rule & 0.95 & 0.94 & 76 & 0.95 & 0.94 \\
 & Multiplicity flag & 1.00 & 1.00 & 80 & 1.00 & 1.00 \\
 & Equivalence flag & 1.00 & 1.00 & 80 & 1.00 & 1.00 \\
 & Robustness flag & 1.00 & 1.00 & 80 & 1.00 & 1.00 \\
\bottomrule
\end{tabular}
\end{table}
}

\inputpreprinttable{\begin{table}[ht]
\centering
\scriptsize
\setlength{\tabcolsep}{2pt}
\caption{\textbf{Generation against human practice.} Distinct alternatives on one menu and in a cohort of 15 menus (75 runs per agent), against one human team and 15 teams (69 teams; brackets: central 95\% of 15-team cohorts), with agent codes mapped into the human categories. Human choices on menu: share of teams' choices on one menu and on any of 15 menus. $p$: Codex vs.\ Claude Code, permutation test (10{,}000); $p=1$ means no reallocation of runs yields a smaller difference. Lag and conclusion rule have no human counterpart.}
\label{tab:si_rq2_generation}
\begin{tabular}{@{}l ccc ccc c cc c cc@{}}
\toprule
 & \multicolumn{3}{c}{One menu or team} & \multicolumn{3}{c}{Cohort of 15} & & \multicolumn{2}{c}{Human choices on one menu} & & \multicolumn{2}{c}{On a cohort of 15 menus} \\
\cmidrule(lr){2-4}\cmidrule(lr){5-7}\cmidrule(lr){9-10}\cmidrule(l){12-13}
Attribute & CC & CX & Humans & CC & CX & Humans [95\%] & $p$ & CC & CX & $p$ & CC & CX \\
\midrule
Countries & 2.88 & 1.88 & 1.06 & 3.20 & 3.36 & 3.87 [3, 4] & 1.000 & 72\% & 49\% & $<$0.001 & 74\% & 74\% \\
Waves & 3.03 & 2.44 & 1.14 & 4.00 & 3.49 & 5.76 [3, 8] & $<$0.001 & 61\% & 23\% & $<$0.001 & 83\% & 58\% \\
Panel rule & 1.03 & 1.37 & 1.03 & 1.37 & 2.00 & 2.00 [2, 2] & $<$0.001 & 65\% & 73\% & 0.005 & 78\% & 100\% \\
Outcome form & 3.00 & 2.39 & 1.06 & 3.00 & 3.00 & 2.99 [3, 3] & 1.000 & 100\% & 78\% & $<$0.001 & 100\% & 100\% \\
Stock source & 1.79 & 1.78 & 1.02 & 3.93 & 3.82 & 3.58 [3, 4] & 0.093 & 62\% & 45\% & 0.001 & 99\% & 99\% \\
Flow measure & 1.91 & 1.59 & 1.13 & 2.00 & 2.00 & 1.91 [1, 2] & 1.000 & 99\% & 97\% & $<$0.001 & 100\% & 100\% \\
Lag & 1.26 & 1.29 & -- & 3.21 & 2.90 & -- & 0.491 & -- & -- & -- & -- & -- \\
Controls & 2.03 & 1.06 & 1.54 & 3.91 & 2.91 & 4.00 [4, 4] & $<$0.001 & 53\% & 28\% & $<$0.001 & 98\% & 74\% \\
Estimator & 3.76 & 2.89 & 1.07 & 5.40 & 6.02 & 5.40 [4, 6] & 0.073 & 69\% & 51\% & $<$0.001 & 93\% & 91\% \\
Inference & 1.79 & 1.57 & 1.03 & 2.85 & 2.81 & 2.98 [3, 3] & 1.000 & 57\% & 48\% & 0.037 & 96\% & 94\% \\
Decision rule & 3.19 & 2.69 & -- & 6.48 & 7.29 & -- & 0.033 & -- & -- & -- & -- & -- \\
\bottomrule
\end{tabular}
\end{table}
}

\inputpreprinttable{\begin{table}[ht]
\centering
\footnotesize
\setlength{\tabcolsep}{4pt}
\caption{\textbf{Menu breadth.} Panel A: mean number of distinct alternatives a run's menu offers for each attribute, pooling the five conditions (75 runs per agent; runs whose menu does not address the attribute are omitted), with a 95\% bootstrap interval and a two-sided permutation test of agent labels. Panel B: mean breadth per run (averaged over the checkpoint's attributes) by condition; $p$ tests whether breadth depends on the condition (permutation of condition labels, statistic: variance of condition means). Checkpoint 1 is written before the agent learns how options will be selected. All tests 10{,}000 permutations.}
\label{tab:si_rq2_breadth}
\begin{tabular}{@{}l l l l l l l@{}}
\toprule
\multicolumn{7}{@{}l}{\textbf{Panel A: by agent}}\\
Attribute & Claude Code & Codex & Codex $-$ Claude Code [95\% CI] & $p$ & & \\
\midrule
Countries & 2.88 & 1.88 & $-$1.000 [$-$1.160, $-$0.840] & $<$0.001 & & \\
Waves & 3.03 & 2.44 & $-$0.587 [$-$0.760, $-$0.413] & $<$0.001 & & \\
Panel rule & 1.03 & 1.37 & +0.345 [+0.220, +0.478] & $<$0.001 & & \\
Outcome form & 4.05 & 3.29 & $-$0.760 [$-$0.907, $-$0.613] & $<$0.001 & & \\
Stock source & 1.88 & 1.81 & $-$0.072 [$-$0.340, +0.185] & 0.617 & & \\
Flow measure & 1.91 & 1.60 & $-$0.304 [$-$0.440, $-$0.157] & $<$0.001 & & \\
Controls & 2.03 & 1.06 & $-$0.965 [$-$1.162, $-$0.766] & $<$0.001 & & \\
Estimator & 3.76 & 2.89 & $-$0.867 [$-$1.080, $-$0.653] & $<$0.001 & & \\
Inference & 2.52 & 1.57 & $-$0.947 [$-$1.133, $-$0.747] & $<$0.001 & & \\
Decision rule & 3.19 & 2.69 & $-$0.493 [$-$0.720, $-$0.267] & $<$0.001 & & \\
\midrule
\multicolumn{7}{@{}l}{\textbf{Panel B: by condition (tailoring check)}}\\
Agent, checkpoint & Self-choice & Deliberation & Random & Underexplored & Assigned team & $p$ \\
\midrule
Claude Code, 1 & 2.24 & 2.40 & 2.40 & 2.29 & 2.31 & 0.402 \\
Claude Code, 2 & 2.44 & 2.45 & 2.53 & 2.45 & 2.47 & 0.962 \\
Claude Code, 3 & 3.07 & 3.13 & 3.10 & 3.33 & 3.07 & 0.473 \\
Claude Code, 4 & 3.13 & 3.27 & 3.00 & 3.07 & 3.47 & 0.393 \\
Codex, 1 & 2.11 & 1.92 & 1.96 & 1.88 & 1.89 & 0.486 \\
Codex, 2 & 2.14 & 2.20 & 2.12 & 2.19 & 2.02 & 0.796 \\
Codex, 3 & 2.07 & 2.27 & 2.17 & 2.50 & 2.17 & 0.195 \\
Codex, 4 & 2.80 & 2.47 & 2.73 & 2.67 & 2.80 & 0.779 \\
\bottomrule
\end{tabular}
\end{table}
}

\inputpreprintlongtable{\begin{scriptsize}
\setlength{\tabcolsep}{2pt}
\begin{longtable}{@{}l l l c c c l c c l@{}}
\caption{\textbf{Concentration of picks against random picks from the same menus.} For each agent, condition and attribute: menu breadth and the number of distinct alternatives offered by the 15 runs together (union); $H_{\mathrm{sel}}$, the normalized entropy of the alternatives actually picked across runs; $H_{\mathrm{rand}}$, the mean and central 95\% of the same entropy when every run instead picks uniformly among its own menu options (10{,}000 simulations); $p$, the share of simulations at least as concentrated as the observed picks; $q$, the Benjamini--Hochberg adjusted value over all 110 tests in the table; and the most frequent pick with its share of runs. Random choice is the empirical check of the simulation.}\label{tab:si_rq2_concentration}\\
\toprule
Agent & Condition & Attribute & Breadth & Union & $H_{\mathrm{sel}}$ & $H_{\mathrm{rand}}$ [95\%] & $p$ & $q$ & Modal pick (share) \\
\midrule
\endfirsthead
\toprule
Agent & Condition & Attribute & Breadth & Union & $H_{\mathrm{sel}}$ & $H_{\mathrm{rand}}$ [95\%] & $p$ & $q$ & Modal pick (share) \\
\midrule
\endhead
\bottomrule
\endlastfoot
Claude Code & Self-choice & Countries & 2.80 & 4 & 0.28 & 0.65 [0.45, 0.80] & $<$0.001 & 0.006 & western (83\%) \\
 &  & Waves & 2.87 & 4 & 0.19 & 0.31 [0.19, 0.39] & 0.022 & 0.104 & 1985, 1990, 1996, 2006, 2016 (64\%) \\
 &  & Panel rule & 1.07 & 2 & 0.00 & 0.07 [0.00, 0.37] & 0.805 & 1.000 & unbalanced (100\%) \\
 &  & Outcome form & 4.13 & 5 & 0.32 & 0.84 [0.66, 0.96] & $<$0.001 & 0.002 & index (86\%) \\
 &  & Stock source & 1.80 & 4 & 0.35 & 0.48 [0.30, 0.62] & 0.045 & 0.159 & un (81\%) \\
 &  & Flow measure & 1.93 & 2 & 0.42 & 0.40 [0.20, 0.50] & 0.493 & 0.872 & netmig (73\%) \\
 &  & Lag & 1.21 & 2 & 0.00 & 0.14 [0.00, 0.34] & 0.427 & 0.825 & lag1 (100\%) \\
 &  & Controls & 1.86 & 4 & 0.79 & 0.67 [0.36, 0.92] & 0.824 & 1.000 & expanded (60\%) \\
 &  & Estimator & 3.87 & 5 & 0.08 & 0.71 [0.55, 0.82] & $<$0.001 & 0.002 & twfe\_linear (97\%) \\
 &  & Inference & 2.27 & 3 & 0.44 & 0.64 [0.36, 0.78] & 0.043 & 0.159 & cluster (70\%) \\
 &  & Decision rule & 3.13 & 6 & 0.42 & 0.59 [0.41, 0.76] & 0.046 & 0.159 & single (53\%) \\
\addlinespace[2pt]
 & Deliberation & Countries & 2.87 & 3 & 0.00 & 0.60 [0.40, 0.67] & $<$0.001 & 0.002 & western (100\%) \\
 &  & Waves & 3.20 & 4 & 0.20 & 0.36 [0.28, 0.40] & 0.001 & 0.012 & 1990, 1996, 2006, 2016 (53\%) \\
 &  & Panel rule & 1.00 & 1 & 0.00 & 0.00 [0.00, 0.00] & 1.000 & 1.000 & unbalanced (100\%) \\
 &  & Outcome form & 4.07 & 5 & 0.45 & 0.83 [0.66, 0.95] & $<$0.001 & 0.008 & index (73\%) \\
 &  & Stock source & 1.67 & 4 & 0.25 & 0.40 [0.25, 0.60] & 0.118 & 0.310 & un (83\%) \\
 &  & Flow measure & 1.93 & 3 & 0.57 & 0.46 [0.21, 0.66] & 0.760 & 1.000 & netmig (62\%) \\
 &  & Lag & 1.27 & 3 & 0.34 & 0.26 [0.00, 0.58] & 0.665 & 1.000 & lag1 (87\%) \\
 &  & Controls & 2.13 & 4 & 0.49 & 0.76 [0.49, 0.95] & 0.037 & 0.154 & expanded (60\%) \\
 &  & Estimator & 3.93 & 5 & 0.13 & 0.70 [0.54, 0.80] & $<$0.001 & 0.002 & twfe\_linear (93\%) \\
 &  & Inference & 2.33 & 4 & 0.23 & 0.71 [0.49, 0.89] & $<$0.001 & 0.002 & wild (90\%) \\
 &  & Decision rule & 3.27 & 6 & 0.41 & 0.66 [0.46, 0.81] & 0.017 & 0.089 & robustness (67\%) \\
\addlinespace[2pt]
 & Random choice & Countries & 2.87 & 3 & 0.66 & 0.62 [0.43, 0.68] & 0.789 & 1.000 & western (43\%) \\
 &  & Waves & 3.13 & 4 & 0.34 & 0.33 [0.22, 0.40] & 0.467 & 0.872 & 1985, 1990, 1996, 2006, 2016 (53\%) \\
 &  & Panel rule & 1.07 & 2 & 0.00 & 0.22 [0.00, 0.65] & 0.665 & 1.000 & unbalanced (100\%) \\
 &  & Outcome form & 3.93 & 4 & 0.84 & 0.79 [0.62, 0.85] & 0.856 & 1.000 & index (29\%) \\
 &  & Stock source & 2.07 & 4 & 0.60 & 0.53 [0.37, 0.69] & 0.773 & 1.000 & un (62\%) \\
 &  & Flow measure & 1.80 & 2 & 0.39 & 0.35 [0.00, 0.50] & 0.692 & 1.000 & netmig (77\%) \\
 &  & Lag & 1.27 & 4 & 0.22 & 0.19 [0.00, 0.43] & 0.833 & 1.000 & lag1 (91\%) \\
 &  & Controls & 2.33 & 4 & 0.63 & 0.81 [0.59, 0.98] & 0.054 & 0.176 & expanded (67\%) \\
 &  & Estimator & 3.87 & 5 & 0.77 & 0.72 [0.56, 0.82] & 0.732 & 1.000 & two\_step (33\%) \\
 &  & Inference & 2.33 & 4 & 0.77 & 0.77 [0.63, 0.92] & 0.562 & 0.923 & cluster (43\%) \\
 &  & Decision rule & 3.00 & 7 & 0.72 & 0.69 [0.51, 0.86] & 0.603 & 0.962 & single (33\%) \\
\addlinespace[2pt]
 & Underexplored & Countries & 3.00 & 3 & 0.66 & 0.61 [0.42, 0.68] & 0.747 & 1.000 & western (40\%) \\
 &  & Waves & 2.87 & 4 & 0.11 & 0.31 [0.18, 0.39] & 0.003 & 0.021 & 1985, 1990, 1996, 2006, 2016 (87\%) \\
 &  & Panel rule & 1.00 & 1 & 0.00 & 0.00 [0.00, 0.00] & 1.000 & 1.000 & unbalanced (100\%) \\
 &  & Outcome form & 4.07 & 5 & 0.40 & 0.79 [0.57, 0.94] & $<$0.001 & 0.008 & index (67\%) \\
 &  & Stock source & 2.00 & 5 & 0.70 & 0.54 [0.36, 0.72] & 0.964 & 1.000 & wb (36\%) \\
 &  & Flow measure & 1.93 & 2 & 0.49 & 0.40 [0.19, 0.50] & 0.961 & 1.000 & both (57\%) \\
 &  & Lag & 1.20 & 3 & 0.22 & 0.09 [0.00, 0.22] & 1.000 & 1.000 & lag1 (91\%) \\
 &  & Controls & 1.80 & 3 & 0.33 & 0.52 [0.00, 0.73] & 0.279 & 0.625 & expanded (83\%) \\
 &  & Estimator & 3.73 & 6 & 0.13 & 0.72 [0.55, 0.86] & $<$0.001 & 0.002 & two\_step (93\%) \\
 &  & Inference & 2.93 & 4 & 0.70 & 0.82 [0.64, 0.97] & 0.081 & 0.227 & wild (53\%) \\
 &  & Decision rule & 3.07 & 6 & 0.58 & 0.66 [0.49, 0.80] & 0.148 & 0.380 & single (60\%) \\
\addlinespace[2pt]
 & Assigned team & Countries & 2.87 & 3 & 0.68 & 0.63 [0.47, 0.68] & 1.000 & 1.000 & western (36\%) \\
 &  & Waves & 3.07 & 4 & 0.28 & 0.32 [0.21, 0.40] & 0.209 & 0.480 & 1985, 1990, 1996, 2006, 2016 (53\%) \\
 &  & Panel rule & 1.00 & 1 & 0.00 & 0.00 [0.00, 0.00] & 1.000 & 1.000 & unbalanced (100\%) \\
 &  & Outcome form & 4.07 & 5 & 0.79 & 0.82 [0.64, 0.95] & 0.315 & 0.693 & index (36\%) \\
 &  & Stock source & 1.87 & 5 & 0.70 & 0.67 [0.50, 0.82] & 0.673 & 1.000 & un (57\%) \\
 &  & Flow measure & 1.93 & 2 & 0.19 & 0.41 [0.19, 0.50] & 0.053 & 0.175 & netmig (93\%) \\
 &  & Lag & 1.36 & 3 & 0.47 & 0.36 [0.00, 0.62] & 0.836 & 1.000 & lag1 (64\%) \\
 &  & Controls & 2.00 & 4 & 0.91 & 0.76 [0.60, 0.91] & 0.992 & 1.000 & expanded (38\%) \\
 &  & Estimator & 3.40 & 6 & 0.84 & 0.75 [0.58, 0.88] & 0.897 & 1.000 & multilevel (33\%) \\
 &  & Inference & 2.73 & 4 & 0.81 & 0.82 [0.59, 0.98] & 0.518 & 0.891 & model (50\%) \\
 &  & Decision rule & 3.47 & 7 & 0.67 & 0.75 [0.58, 0.89] & 0.157 & 0.392 & single (47\%) \\
\addlinespace[2pt]
\midrule
Codex & Self-choice & Countries & 2.27 & 3 & 0.35 & 0.60 [0.40, 0.68] & 0.013 & 0.074 & western (75\%) \\
 &  & Waves & 2.60 & 3 & 0.07 & 0.29 [0.21, 0.32] & $<$0.001 & 0.002 & 1990, 1996, 2006, 2016 (93\%) \\
 &  & Panel rule & 1.25 & 2 & 0.72 & 0.76 [0.47, 0.97] & 0.579 & 0.936 & unbalanced (80\%) \\
 &  & Outcome form & 3.33 & 4 & 0.53 & 0.78 [0.62, 0.86] & 0.006 & 0.032 & index (67\%) \\
 &  & Stock source & 2.07 & 5 & 0.44 & 0.65 [0.46, 0.81] & 0.025 & 0.114 & oecd (69\%) \\
 &  & Flow measure & 1.33 & 2 & 0.20 & 0.24 [0.00, 0.45] & 0.497 & 0.872 & netmig (92\%) \\
 &  & Lag & 1.10 & 3 & 0.69 & 0.63 [0.57, 0.69] & 1.000 & 1.000 & lag1 (57\%) \\
 &  & Controls & 1.00 & 1 & 0.00 & 0.00 [0.00, 0.00] & 1.000 & 1.000 & expanded (100\%) \\
 &  & Estimator & 2.73 & 5 & 0.30 & 0.59 [0.38, 0.75] & 0.003 & 0.021 & twfe\_linear (73\%) \\
 &  & Inference & 1.40 & 2 & 0.00 & 0.31 [0.00, 0.47] & 0.045 & 0.159 & cluster (100\%) \\
 &  & Decision rule & 2.80 & 6 & 0.35 & 0.66 [0.46, 0.81] & 0.004 & 0.026 & joint (80\%) \\
\addlinespace[2pt]
 & Deliberation & Countries & 1.73 & 3 & 0.36 & 0.55 [0.36, 0.66] & 0.038 & 0.154 & western (73\%) \\
 &  & Waves & 2.33 & 4 & 0.12 & 0.30 [0.20, 0.37] & $<$0.001 & 0.004 & 1990, 1996, 2006, 2016 (86\%) \\
 &  & Panel rule & 1.55 & 2 & 0.72 & 0.94 [0.72, 1.00] & 0.076 & 0.219 & unbalanced (80\%) \\
 &  & Outcome form & 3.27 & 4 & 0.65 & 0.79 [0.63, 0.86] & 0.032 & 0.139 & index (47\%) \\
 &  & Stock source & 2.00 & 5 & 0.55 & 0.60 [0.37, 0.80] & 0.328 & 0.701 & oecd (64\%) \\
 &  & Flow measure & 1.67 & 3 & 0.30 & 0.47 [0.19, 0.71] & 0.177 & 0.423 & netmig (86\%) \\
 &  & Lag & 1.30 & 2 & 0.50 & 0.48 [0.41, 0.50] & 1.000 & 1.000 & lag1 (50\%) \\
 &  & Controls & 1.00 & 1 & 0.00 & 0.00 [0.00, 0.00] & 1.000 & 1.000 & expanded (100\%) \\
 &  & Estimator & 3.13 & 7 & 0.33 & 0.67 [0.45, 0.84] & 0.001 & 0.010 & twfe\_linear (67\%) \\
 &  & Inference & 1.40 & 2 & 0.00 & 0.31 [0.00, 0.48] & 0.057 & 0.180 & cluster (100\%) \\
 &  & Decision rule & 2.47 & 7 & 0.46 & 0.68 [0.48, 0.85] & 0.020 & 0.101 & joint (67\%) \\
\addlinespace[2pt]
 & Random choice & Countries & 1.87 & 4 & 0.75 & 0.65 [0.40, 0.81] & 0.848 & 1.000 & western (44\%) \\
 &  & Waves & 2.33 & 3 & 0.26 & 0.28 [0.19, 0.32] & 0.347 & 0.721 & 1990, 1996, 2006, 2016 (50\%) \\
 &  & Panel rule & 1.55 & 2 & 0.00 & 0.76 [0.00, 0.97] & 0.118 & 0.310 & unbalanced (100\%) \\
 &  & Outcome form & 3.20 & 4 & 0.79 & 0.77 [0.60, 0.85] & 0.628 & 0.986 & ordinal (40\%) \\
 &  & Stock source & 1.50 & 5 & 0.50 & 0.62 [0.50, 0.81] & 0.070 & 0.214 & oecd (58\%) \\
 &  & Flow measure & 1.79 & 3 & 0.63 & 0.52 [0.30, 0.72] & 0.840 & 1.000 & netmig (57\%) \\
 &  & Lag & 1.20 & 3 & 0.63 & 0.54 [0.33, 0.73] & 0.835 & 1.000 & none (67\%) \\
 &  & Controls & 1.00 & 2 & 0.46 & 0.46 [0.46, 0.46] & 1.000 & 1.000 & expanded (67\%) \\
 &  & Estimator & 2.87 & 6 & 0.69 & 0.71 [0.55, 0.85] & 0.384 & 0.768 & twfe\_linear (47\%) \\
 &  & Inference & 1.47 & 2 & 0.31 & 0.36 [0.20, 0.48] & 0.403 & 0.792 & cluster (85\%) \\
 &  & Decision rule & 2.73 & 7 & 0.78 & 0.77 [0.58, 0.90] & 0.527 & 0.893 & joint (40\%) \\
\addlinespace[2pt]
 & Underexplored & Countries & 1.87 & 4 & 0.68 & 0.68 [0.56, 0.82] & 0.484 & 0.872 & western (60\%) \\
 &  & Waves & 2.27 & 4 & 0.08 & 0.28 [0.16, 0.37] & 0.002 & 0.015 & 1990, 1996, 2006, 2016 (92\%) \\
 &  & Panel rule & 1.46 & 2 & 0.92 & 0.91 [0.50, 0.99] & 0.559 & 0.923 & unbalanced (67\%) \\
 &  & Outcome form & 3.33 & 4 & 0.52 & 0.78 [0.62, 0.85] & 0.002 & 0.015 & latent (64\%) \\
 &  & Stock source & 2.13 & 5 & 0.71 & 0.67 [0.48, 0.77] & 0.724 & 1.000 & oecd (46\%) \\
 &  & Flow measure & 1.73 & 2 & 0.50 & 0.44 [0.30, 0.50] & 1.000 & 1.000 & both (50\%) \\
 &  & Lag & 1.64 & 3 & 0.46 & 0.44 [0.00, 0.79] & 0.828 & 1.000 & other (67\%) \\
 &  & Controls & 1.00 & 1 & 0.00 & 0.00 [0.00, 0.00] & 1.000 & 1.000 & expanded (100\%) \\
 &  & Estimator & 3.07 & 6 & 0.69 & 0.73 [0.53, 0.87] & 0.331 & 0.701 & bayesian (36\%) \\
 &  & Inference & 1.93 & 3 & 0.69 & 0.58 [0.36, 0.76] & 0.913 & 1.000 & model (60\%) \\
 &  & Decision rule & 2.67 & 8 & 0.61 & 0.72 [0.52, 0.89] & 0.108 & 0.298 & bayesian (33\%) \\
\addlinespace[2pt]
 & Assigned team & Countries & 1.67 & 3 & 0.68 & 0.62 [0.43, 0.68] & 1.000 & 1.000 & bf13 (36\%) \\
 &  & Waves & 2.67 & 3 & 0.27 & 0.29 [0.21, 0.32] & 0.210 & 0.480 & 1990, 1996, 2006, 2016 (60\%) \\
 &  & Panel rule & 1.08 & 2 & 0.54 & 0.54 [0.54, 0.54] & 1.000 & 1.000 & unbalanced (88\%) \\
 &  & Outcome form & 3.33 & 4 & 0.67 & 0.78 [0.62, 0.86] & 0.073 & 0.216 & index (60\%) \\
 &  & Stock source & 1.29 & 4 & 0.44 & 0.36 [0.24, 0.44] & 1.000 & 1.000 & stock\_nosource (69\%) \\
 &  & Flow measure & 1.50 & 3 & 0.21 & 0.38 [0.00, 0.59] & 0.170 & 0.415 & netmig (92\%) \\
 &  & Lag & 1.12 & 3 & 0.49 & 0.59 [0.49, 0.69] & 0.499 & 0.872 & none (57\%) \\
 &  & Controls & 1.20 & 4 & 0.88 & 0.89 [0.88, 0.91] & 0.497 & 0.872 & bf (50\%) \\
 &  & Estimator & 2.67 & 7 & 0.86 & 0.71 [0.49, 0.88] & 0.962 & 1.000 & multilevel (27\%) \\
 &  & Inference & 1.67 & 3 & 0.61 & 0.64 [0.38, 0.77] & 0.361 & 0.736 & model (67\%) \\
 &  & Decision rule & 2.80 & 7 & 0.61 & 0.77 [0.60, 0.89] & 0.039 & 0.154 & joint (43\%) \\
\addlinespace[2pt]
\end{longtable}
\end{scriptsize}
}

\inputpreprinttable{\begin{table}[ht]
\centering
\footnotesize
\setlength{\tabcolsep}{4pt}
\caption{\textbf{Robustness of the selection results.} \emph{Panel A, path dependence:} menus of self-choice and deliberation runs compared with random-choice menus, by the diversity a content-blind pick would yield (normalized entropy, random minus condition) and by the total-variation distance between the implied pick distributions; means over attributes; permutation of condition labels over runs (10{,}000). Checkpoint 1 is written before any pick and serves as a placebo. \emph{Panel B, position bias:} share of picks on the first-listed option of a menu or sub-menu, against the share expected from uniform picks; one-sided $p$ from 10{,}000 simulated uniform picks. \emph{Panel C, multiple comparisons:} concentration tests (Table~\ref{tab:si_rq2_concentration}) significant at $p<0.05$, after Benjamini--Hochberg correction within each selector's eleven tests (BH) and after Holm correction within the same family.}
\label{tab:si_rq2_robustness}
\begin{tabular}{@{}l l l c c c c@{}}
\toprule
\multicolumn{7}{@{}l}{\textbf{Panel A: path dependence (menus vs.\ random-choice menus)}}\\
Agent & Selector & Checkpoints & $\Delta$ entropy & $p$ & Distance & $p$ \\
\midrule
Claude Code & Self-choice & 2-4 & +0.066 & 0.051 & 0.158 & 0.001 \\
Claude Code & Self-choice & 1 (placebo) & +0.008 & 0.836 & 0.045 & 0.708 \\
Claude Code & Deliberation & 2-4 & +0.015 & 0.648 & 0.120 & 0.076 \\
Claude Code & Deliberation & 1 (placebo) & +0.050 & 0.710 & 0.067 & 0.116 \\
Codex & Self-choice & 2-4 & +0.101 & 0.042 & 0.187 & 0.051 \\
Codex & Self-choice & 1 (placebo) & +0.062 & 0.290 & 0.103 & 0.544 \\
Codex & Deliberation & 2-4 & +0.068 & 0.222 & 0.159 & 0.231 \\
Codex & Deliberation & 1 (placebo) & +0.018 & 0.609 & 0.087 & 0.821 \\
\midrule
\multicolumn{7}{@{}l}{\textbf{Panel B: position bias}}\\
Agent & Selector & Picks & First listed & Expected & $p$ & \\
\midrule
Claude Code & Deliberation & 77 & 27\% & 25\% & 0.387 & \\
Claude Code & Random choice & 90 & 24\% & 27\% & 0.760 & \\
Claude Code & Self-choice & 86 & 36\% & 29\% & 0.085 & \\
Claude Code & Assigned team & 60 & 30\% & 23\% & 0.106 & \\
Claude Code & Underexplored & 60 & 2\% & 22\% & 1.000 & \\
Codex & Deliberation & 60 & 50\% & 30\% & $<$0.001 & \\
Codex & Random choice & 66 & 39\% & 32\% & 0.105 & \\
Codex & Self-choice & 60 & 50\% & 31\% & 0.003 & \\
Codex & Assigned team & 59 & 69\% & 30\% & $<$0.001 & \\
Codex & Underexplored & 57 & 12\% & 30\% & 0.999 & \\
\midrule
\multicolumn{7}{@{}l}{\textbf{Panel C: multiple comparisons}}\\
Agent & Selector & Tests & $p<0.05$ & BH $q<0.05$ & Holm & \\
\midrule
Claude Code & Deliberation & 11 & 7 & 6 & 5 & \\
Claude Code & Self-choice & 11 & 7 & 3 & 3 & \\
Codex & Deliberation & 11 & 5 & 3 & 2 & \\
Codex & Self-choice & 11 & 7 & 5 & 1 & \\
\bottomrule
\end{tabular}
\end{table}
}

\inputpreprinttable{\begin{table}[ht]
\centering
\footnotesize
\setlength{\tabcolsep}{3.5pt}
\caption{\textbf{Preferred alternatives or list position: a choice model of the agents' picks.} Conditional logit model in which each pick is a choice among the options on one menu or sub-menu. Popularity: share of the agent's other runs in the same condition (current run left out) whose picks include the alternatives the option proposes, averaged over the attributes it settles; odds ratio per 10 percentage points. Position: option listed first. Each effect is estimated with the other held fixed. Brackets: 95\% cluster-bootstrap interval over runs; $p$: permutation of popularity scores or list positions within each menu (10{,}000). Head-to-head: menus where the first-listed option is not the most popular one (ties excluded); counts of picks of the first-listed and of the most popular option; $p$: two-sided exact binomial test.}
\label{tab:si_rq2_choice_model}
\begin{tabular}{@{}l l c l c l c c c c@{}}
\toprule
 & & & \multicolumn{2}{c}{Popularity (per 10 pp)} & \multicolumn{2}{c}{Listed first} & \multicolumn{3}{c}{Head-to-head} \\
\cmidrule(lr){4-5}\cmidrule(lr){6-7}\cmidrule(l){8-10}
Agent & Selector & Picks & Odds ratio [95\% CI] & $p$ & Odds ratio [95\% CI] & $p$ & First & Most popular & $p$ \\
\midrule
Claude Code & Self-choice & 63 & 1.52 [1.30, 2.17] & $<$0.001 & 1.01 [0.44, 1.84] & 0.974 & 2 & 20 & $<$0.001 \\
Claude Code & Deliberation & 63 & 1.56 [1.35, 2.12] & $<$0.001 & 1.44 [0.81, 2.38] & 0.337 & 4 & 30 & $<$0.001 \\
Codex & Self-choice & 60 & 1.40 [1.26, 1.71] & $<$0.001 & 1.43 [0.53, 3.14] & 0.345 & 8 & 19 & 0.052 \\
Codex & Deliberation & 60 & 1.47 [1.30, 1.79] & $<$0.001 & 1.64 [0.79, 3.19] & 0.148 & 7 & 13 & 0.263 \\
\bottomrule
\end{tabular}
\end{table}
}

\inputpreprinttable{\begin{table}[ht]
\centering
\footnotesize
\setlength{\tabcolsep}{4pt}
\caption{\textbf{Preferred alternatives or list position, by attribute.} For each attribute on which self-choice picks are concentrated ($p<0.05$), how often runs pick the most frequently picked alternative when it is listed first on their menu and when it is listed later. Runs whose menu does not offer the alternative are omitted.}
\label{tab:si_rq2_content_position}
\begin{tabular}{@{}l l l c c c c@{}}
\toprule
Agent & Attribute & Most frequent pick & Listed first (runs) & Picked & Listed later (runs) & Picked \\
\midrule
Claude Code & Countries & western & 1 & 100\% & 9 & 100\% \\
Claude Code & Waves & 1985, 1990, 1996, 2006, 2016 & 2 & 100\% & 12 & 58\% \\
Claude Code & Outcome form & index & 0 & -- & 14 & 86\% \\
Claude Code & Stock source & un & 9 & 100\% & 2 & 100\% \\
Claude Code & Estimator & twfe\_linear & 14 & 100\% & 1 & 100\% \\
Claude Code & Inference & cluster & 11 & 82\% & 4 & 50\% \\
Claude Code & Decision rule & single & 13 & 54\% & 1 & 100\% \\
Codex & Countries & western & 4 & 75\% & 8 & 75\% \\
Codex & Waves & 1990, 1996, 2006, 2016 & 2 & 100\% & 13 & 92\% \\
Codex & Outcome form & index & 1 & 100\% & 14 & 64\% \\
Codex & Stock source & oecd & 7 & 100\% & 4 & 50\% \\
Codex & Estimator & twfe\_linear & 11 & 82\% & 4 & 50\% \\
Codex & Inference & cluster & 14 & 100\% & 0 & -- \\
Codex & Decision rule & joint & 14 & 86\% & 1 & 0\% \\
\bottomrule
\end{tabular}
\end{table}
}

\inputpreprinttable{\begin{table}[ht]
\centering
\footnotesize
\setlength{\tabcolsep}{3pt}
\caption{\textbf{Where the gap to human cohorts sits.} Collective gap to human cohorts (cohorts of 15; \% of the human value) on decisions settled by a menu alternative (33: country-set flags, waves, panel, outcome form, immigration measure, estimator family, inference, social spending and employment rate) and on decisions the agent fills in (126), split from the codebook before analysis. Last block: agent-filled decisions of random-choice runs, controls (46) vs.\ the rest (80). Brackets: 95\% bootstrap CI (none for coverage); $p$: permutation test (10{,}000).}
\label{tab:si_rq2_decision_split}
\begin{tabular}{@{}l l l l l l l@{}}
\toprule
 & & & \multicolumn{2}{c}{Menu-settled decisions} & \multicolumn{2}{c}{Agent-filled decisions} \\
\cmidrule(lr){4-5}\cmidrule(l){6-7}
Agent & Condition & Metric & Gap (\%) [95\% CI] & $p$ & Gap (\%) [95\% CI] & $p$ \\
\midrule
Claude Code & Random choice & Coverage & +12.5 & 0.060 & $-$5.9 & 0.479 \\
 &  & Dispersion & $-$3.8 [$-$16.6, +9.2] & 0.596 & $-$14.5 [$-$37.7, +10.7] & 0.249 \\
 &  & Entropy & +8.0 [$-$8.1, +15.9] & 0.246 & $-$5.7 [$-$28.7, +9.5] & 0.640 \\
\addlinespace[2pt]
 & Self-choice & Coverage & +4.5 & 0.417 & $-$33.5 & $<$0.001 \\
 &  & Dispersion & $-$40.6 [$-$56.0, $-$25.9] & $<$0.001 & $-$48.2 [$-$67.5, $-$28.8] & $<$0.001 \\
 &  & Entropy & $-$14.1 [$-$26.9, $-$4.7] & 0.032 & $-$38.8 [$-$58.6, $-$22.4] & 0.001 \\
\addlinespace[2pt]
 & Deliberation & Coverage & $-$3.5 & 0.539 & $-$31.8 & $<$0.001 \\
 &  & Dispersion & $-$51.7 [$-$65.6, $-$37.3] & $<$0.001 & $-$61.4 [$-$77.4, $-$44.6] & $<$0.001 \\
 &  & Entropy & $-$25.3 [$-$37.0, $-$15.7] & $<$0.001 & $-$48.0 [$-$64.9, $-$33.2] & $<$0.001 \\
\midrule
Codex & Random choice & Coverage & +4.5 & 0.486 & $-$25.3 & $<$0.001 \\
 &  & Dispersion & $-$11.2 [$-$28.8, +5.3] & 0.127 & $-$30.6 [$-$53.8, $-$5.3] & 0.015 \\
 &  & Entropy & $-$3.7 [$-$23.1, +6.3] & 0.605 & $-$23.9 [$-$46.3, $-$7.7] & 0.047 \\
\addlinespace[2pt]
 & Self-choice & Coverage & $-$3.5 & 0.595 & $-$30.2 & $<$0.001 \\
 &  & Dispersion & $-$33.6 [$-$47.9, $-$21.0] & $<$0.001 & $-$29.6 [$-$49.9, $-$10.6] & 0.016 \\
 &  & Entropy & $-$26.0 [$-$41.6, $-$17.4] & $<$0.001 & $-$28.8 [$-$48.4, $-$15.6] & 0.015 \\
\addlinespace[2pt]
 & Deliberation & Coverage & +0.5 & 0.942 & $-$23.7 & 0.002 \\
 &  & Dispersion & $-$17.9 [$-$33.3, $-$1.9] & 0.014 & $-$30.3 [$-$56.9, $-$1.9] & 0.017 \\
 &  & Entropy & $-$7.3 [$-$24.2, +1.5] & 0.303 & $-$23.8 [$-$49.8, $-$5.6] & 0.060 \\
\midrule
\multicolumn{7}{@{}l}{\textbf{Agent-filled decisions of random-choice runs, controls separated}}\\
 & & & \multicolumn{2}{c}{Controls (46)} & \multicolumn{2}{c}{Other agent-filled (80)} \\
\midrule
Claude Code & Random choice & Coverage & $-$11.8 & 0.484 & $-$4.0 & 0.616 \\
 &  & Dispersion & +3.8 [$-$18.7, +25.7] & 0.823 & $-$20.6 [$-$49.9, +10.8] & 0.168 \\
 &  & Entropy & $-$0.4 [$-$25.3, +16.5] & 0.978 & $-$7.7 [$-$35.9, +13.0] & 0.582 \\
\addlinespace[2pt]
Codex & Random choice & Coverage & $-$25.4 & 0.145 & $-$25.3 & $<$0.001 \\
 &  & Dispersion & $-$29.6 [$-$49.4, $-$9.2] & 0.087 & $-$30.9 [$-$58.7, +0.7] & 0.035 \\
 &  & Entropy & $-$30.7 [$-$53.0, $-$14.1] & 0.075 & $-$21.3 [$-$46.8, $-$2.0] & 0.127 \\
\bottomrule
\end{tabular}
\end{table}
}

\inputpreprinttable{\begin{table}[ht]
\centering
\footnotesize
\setlength{\tabcolsep}{3.5pt}
\caption{\textbf{Selection effects in the realized analyses.} Each selector minus random choice, which picks uniformly from the same agent-generated menus. The first row of each block is the generation limit, random choice minus human cohorts. Collective: cohort of 15 analysts; individual: mean over analysts. Brackets: 95\% bootstrap interval over analysts (none for collective coverage); $p$: two-sided permutation test over analyst labels. All draws 10{,}000. Method decisions coded with the automated annotator.}
\label{tab:si_rq2_selection}
\begin{tabular}{@{}l l l l l l l@{}}
\toprule
Agent & Contrast & Metric & Collective $\Delta$ [95\% CI] & $p$ & Individual $\Delta$ [95\% CI] & $p$ \\
\midrule
Claude Code & Random choice $-$ humans & Coverage & $-$0.003 & 0.928 & +0.067 [+0.028, +0.102] & $<$0.001 \\
 &  & Dispersion & $-$0.017 [$-$0.044, +0.014] & 0.239 & +0.032 [+0.023, +0.041] & $<$0.001 \\
 &  & Entropy & $-$0.004 [$-$0.069, +0.035] & 0.891 & +0.083 [+0.063, +0.102] & $<$0.001 \\
\addlinespace[2pt]
 & Self-choice $-$ random & Coverage & $-$0.119 & 0.031 & +0.030 [$-$0.004, +0.069] & 0.135 \\
 &  & Dispersion & $-$0.053 [$-$0.090, $-$0.019] & 0.008 & +0.002 [$-$0.011, +0.015] & 0.816 \\
 &  & Entropy & $-$0.098 [$-$0.151, $-$0.030] & 0.009 & +0.002 [$-$0.024, +0.030] & 0.897 \\
\addlinespace[2pt]
 & Deliberation $-$ random & Coverage & $-$0.126 & 0.082 & +0.040 [+0.005, +0.078] & 0.032 \\
 &  & Dispersion & $-$0.073 [$-$0.106, $-$0.040] & $<$0.001 & $-$0.004 [$-$0.014, +0.006] & 0.504 \\
 &  & Entropy & $-$0.131 [$-$0.179, $-$0.064] & $<$0.001 & $-$0.006 [$-$0.027, +0.016] & 0.608 \\
\addlinespace[2pt]
 & Underexplored $-$ random & Coverage & $-$0.044 & 0.288 & +0.021 [$-$0.021, +0.065] & 0.390 \\
 &  & Dispersion & $-$0.016 [$-$0.050, +0.018] & 0.381 & +0.011 [$-$0.008, +0.032] & 0.333 \\
 &  & Entropy & $-$0.025 [$-$0.087, +0.042] & 0.457 & +0.020 [$-$0.017, +0.062] & 0.353 \\
\addlinespace[2pt]
 & Assigned team $-$ random & Coverage & +0.013 & 0.727 & +0.001 [$-$0.051, +0.054] & 0.977 \\
 &  & Dispersion & +0.004 [$-$0.034, +0.043] & 0.826 & $-$0.011 [$-$0.022, $-$0.001] & 0.058 \\
 &  & Entropy & $-$0.000 [$-$0.070, +0.064] & 0.994 & $-$0.026 [$-$0.050, $-$0.003] & 0.045 \\
\midrule
Codex & Random choice $-$ humans & Coverage & $-$0.091 & 0.003 & +0.032 [+0.006, +0.057] & 0.041 \\
 &  & Dispersion & $-$0.037 [$-$0.067, $-$0.006] & 0.008 & +0.017 [+0.012, +0.024] & $<$0.001 \\
 &  & Entropy & $-$0.056 [$-$0.121, $-$0.016] & 0.058 & +0.041 [+0.029, +0.054] & $<$0.001 \\
\addlinespace[2pt]
 & Self-choice $-$ random & Coverage & $-$0.031 & 0.259 & $-$0.013 [$-$0.040, +0.015] & 0.400 \\
 &  & Dispersion & $-$0.011 [$-$0.045, +0.022] & 0.574 & $-$0.003 [$-$0.011, +0.003] & 0.358 \\
 &  & Entropy & $-$0.036 [$-$0.088, +0.023] & 0.294 & $-$0.011 [$-$0.028, +0.004] & 0.196 \\
\addlinespace[2pt]
 & Deliberation $-$ random & Coverage & $-$0.000 & 1.000 & $-$0.003 [$-$0.041, +0.030] & 0.886 \\
 &  & Dispersion & $-$0.003 [$-$0.044, +0.039] & 0.890 & +0.004 [$-$0.005, +0.012] & 0.415 \\
 &  & Entropy & $-$0.004 [$-$0.074, +0.066] & 0.923 & +0.007 [$-$0.012, +0.025] & 0.504 \\
\addlinespace[2pt]
 & Underexplored $-$ random & Coverage & +0.031 & 0.465 & $-$0.034 [$-$0.064, $-$0.002] & 0.054 \\
 &  & Dispersion & +0.012 [$-$0.020, +0.043] & 0.437 & $-$0.005 [$-$0.013, +0.004] & 0.321 \\
 &  & Entropy & +0.011 [$-$0.045, +0.065] & 0.697 & $-$0.020 [$-$0.035, $-$0.005] & 0.016 \\
\addlinespace[2pt]
 & Assigned team $-$ random & Coverage & +0.082 & 0.008 & $-$0.010 [$-$0.044, +0.027] & 0.608 \\
 &  & Dispersion & +0.020 [$-$0.019, +0.058] & 0.295 & $-$0.003 [$-$0.011, +0.005] & 0.480 \\
 &  & Entropy & +0.031 [$-$0.040, +0.093] & 0.376 & $-$0.011 [$-$0.028, +0.006] & 0.237 \\
\bottomrule
\end{tabular}
\end{table}
}

\clearpage
\clearpage

\section{RQ3: Model or scaffold}\label{si:model_scaffold}

This section reports the analyses behind Fig.~\ref{fig:model_scaffold}.

\paragraph{Shared scaffold.}
To separate model from scaffold effects, we built a minimal scaffold in which the underlying model can be swapped. It guides the model through four fixed steps: explore the data, write a research design, implement and run the analysis, and report a conclusion. Each step is a structured model call; failed code or invalid output is returned for repair, up to five times. Code could be written in Python or R and run for up to two hours, with web access available throughout. We ran the scaffold with Claude Opus 4.7 and GPT-5.5 at the same extra-high reasoning setting. Of 15 runs per model, all Opus runs and 14 GPT-5.5 runs completed.

\paragraph{Random-choice condition.}
For Opus 4.7, we also ran a random-choice condition using the same four checkpoints as in the main experiment. At each checkpoint, the scaffold randomly selected among the options generated by the model using a pre-committed sequence of uniform draws (seed 20261015). Because the scaffold decomposes checkpoints into multiple subdecisions, each run made 11--17 random selections. Fourteen of 15 runs completed.

\paragraph{Coding and comparisons.}
All runs were coded with the same automated annotator used elsewhere in the paper and re-executed to verify their reported results. We compare each model in the shared scaffold with the corresponding commercial coding agent, with human teams, and with the other model in the same scaffold. We use the same diversity estimators, bootstrap intervals, and two-sided permutation tests as in the main analysis (10{,}000 draws). Because the smallest custom cohorts contain 14 runs, all collective comparisons in this section use cohorts of 14 analysts.

\paragraph{Results.}
Both models in the shared scaffold reproduce the individual--collective reversal: single runs are more diverse than single human teams on all three measures, whereas cohorts are less diverse than human cohorts (Table~\ref{tab:si_model_scaffold}). In contrast, the differences between Claude Code and Codex do not persist in the shared scaffold: the commercial agents differ on all six individual- and collective-level measures, whereas Opus 4.7 and GPT-5.5 differ on none. Random-choice Opus runs also closely reproduce the Claude Code result: they do not differ from Claude Code's random-choice runs on any measure, match human cohorts collectively, and exceed human teams individually (Table~\ref{tab:si_custom_random_full}). Random choice increases collective diversity relative to the shared scaffold's end-to-end condition on all three measures.

\inputpreprinttable{\begin{table}[ht]
\centering
\scriptsize
\setlength{\tabcolsep}{2.5pt}
\caption{\textbf{Model or scaffold: end-to-end runs of commercial and custom-built agents.} Two-level diversity of human teams (69), Claude Code (CC, 30 runs), Codex (CX, 30), and a custom-built agent running Claude Opus 4.7 (Opus, 15) or GPT-5.5 (GPT, 14). Individual: mean over analysts; collective: cohort of 14 analysts. The last four columns give two-sided permutation $p$ (10{,}000 draws) for the differences between the custom agents and the commercial agent of the same model family, between the two commercial agents, and between the two custom agents.}
\label{tab:si_model_scaffold}
\begin{tabular}{@{}l l ccccc cccc@{}}
\toprule
 & & \multicolumn{5}{c}{Value} & \multicolumn{4}{c}{$p$} \\
\cmidrule(lr){3-7}\cmidrule(l){8-11}
Level & Metric & Humans & CC & Opus & CX & GPT & Opus vs.\ CC & GPT vs.\ CX & CC vs.\ CX & Opus vs.\ GPT \\
\midrule
Individual & Coverage & 0.232 & 0.346 & 0.287 & 0.315 & 0.288 & $<$0.001 & 0.065 & $<$0.001 & 0.956 \\
 & Dispersion & 0.015 & 0.052 & 0.048 & 0.043 & 0.041 & 0.422 & 0.634 & 0.018 & 0.082 \\
 & Entropy & 0.028 & 0.118 & 0.105 & 0.089 & 0.090 & 0.263 & 0.939 & 0.003 & 0.149 \\
\addlinespace
Collective & Coverage & 0.537 & 0.515 & 0.447 & 0.432 & 0.440 & 0.039 & 0.958 & 0.002 & 0.858 \\
 & Dispersion & 0.154 & 0.080 & 0.102 & 0.062 & 0.106 & 0.137 & $<$0.001 & 0.011 & 0.804 \\
 & Entropy & 0.332 & 0.228 & 0.264 & 0.182 & 0.259 & 0.254 & 0.003 & 0.007 & 0.834 \\
\bottomrule
\end{tabular}
\end{table}
}

\inputpreprinttable{\begin{table}[ht]
\centering
\scriptsize
\setlength{\tabcolsep}{3pt}
\caption{\textbf{Random choice with the custom-built agent: all contrasts.} Custom agent (Claude Opus 4.7) random choice (14 runs) and end-to-end (15), Claude Code random choice (15) and end-to-end (30), human teams (69). Individual: mean over analysts; collective: cohort of 14 analysts. Brackets: 95\% bootstrap interval over analysts (none for collective coverage); $p$: two-sided permutation test over analyst labels (10{,}000 draws).}
\label{tab:si_custom_random_full}
\begin{tabular}{@{}l l l l l l@{}}
\toprule
Contrast & Metric & Individual $\Delta$ [95\% CI] & $p$ & Collective $\Delta$ [95\% CI] & $p$ \\
\midrule
Custom agent random $-$ Claude Code random & Coverage & +0.008 [$-$0.035, +0.055] & 0.741 & $-$0.001 & 0.997 \\
 & Dispersion & $-$0.002 [$-$0.014, +0.011] & 0.796 & +0.006 [$-$0.028, +0.038] & 0.723 \\
 & Entropy & $-$0.010 [$-$0.037, +0.017] & 0.486 & +0.004 [$-$0.053, +0.057] & 0.895 \\
\addlinespace
Custom agent random $-$ humans & Coverage & +0.075 [+0.044, +0.108] & $<$0.001 & $-$0.002 & 0.953 \\
 & Dispersion & +0.030 [+0.020, +0.040] & $<$0.001 & $-$0.010 [$-$0.034, +0.011] & 0.463 \\
 & Entropy & +0.072 [+0.052, +0.093] & $<$0.001 & +0.001 [$-$0.057, +0.027] & 0.970 \\
\addlinespace
Claude Code random $-$ humans & Coverage & +0.067 [+0.027, +0.102] & $<$0.001 & $-$0.001 & 0.979 \\
 & Dispersion & +0.032 [+0.023, +0.041] & $<$0.001 & $-$0.017 [$-$0.045, +0.013] & 0.238 \\
 & Entropy & +0.083 [+0.063, +0.102] & $<$0.001 & $-$0.003 [$-$0.066, +0.036] & 0.931 \\
\addlinespace
Custom agent random $-$ custom agent end-to-end & Coverage & +0.020 [$-$0.018, +0.061] & 0.343 & +0.088 & 0.005 \\
 & Dispersion & $-$0.003 [$-$0.014, +0.008] & 0.584 & +0.041 [+0.008, +0.075] & 0.029 \\
 & Entropy & $-$0.004 [$-$0.026, +0.019] & 0.733 & +0.069 [+0.012, +0.116] & 0.035 \\
\addlinespace
Claude Code random $-$ Claude Code end-to-end & Coverage & $-$0.047 [$-$0.088, $-$0.012] & 0.004 & +0.021 & 0.542 \\
 & Dispersion & $-$0.006 [$-$0.016, +0.005] & 0.328 & +0.057 [+0.030, +0.086] & $<$0.001 \\
 & Entropy & $-$0.007 [$-$0.031, +0.016] & 0.571 & +0.101 [+0.036, +0.135] & $<$0.001 \\
\bottomrule
\end{tabular}
\end{table}
}

\end{document}